\documentclass[10pt,twocolumn,letterpaper]{article}
\usepackage[T1]{fontenc}
\usepackage[pagenumbers]{cvpr}

\makeatletter
\renewcommand{\paragraph}{\@startsection{paragraph}{4}{\z@}
  {.5em}{-.5em}{\normalfont\normalsize\bfseries}}
\makeatother

\usepackage{multirow}
\usepackage{array}
\usepackage{colortbl}
\newcommand{\best}[1]{\textbf{#1}}
\definecolor{metriccol}{gray}{0.93}

\definecolor{arxivlink}{rgb}{0.19,0.46,0.73}
\usepackage[pagebackref,breaklinks,colorlinks,allcolors=arxivlink]{hyperref}
\def\confName{CVPR}
\def\confYear{2027}

\title{Does Stronger CLIP Generalization Transfer to Zero-Shot Anomaly Detection?}
\author{Jinwoo Jang\textsuperscript{*}, Jaehyuk Heo\textsuperscript{*}, Pilsung Kang\textsuperscript{\textdagger}\\[4pt]
{\large Seoul National University}\\[2pt]
{\normalsize \textsuperscript{*}Equal contribution. \textsuperscript{\textdagger}Corresponding author.}}

\makeatletter
\patchcmd{\@maketitle}{\vskip .375in}{\vskip 0pt}{}{\PackageError{arxiv}{Title spacing patch failed}{}}
\patchcmd{\@maketitle}{\vspace*{12pt}}{\vspace*{7pt}}{}{\PackageError{arxiv}{Title spacing patch failed}{}}
\patchcmd{\@maketitle}{\vspace*{24pt}}{\vspace*{10pt}}{}{\PackageError{arxiv}{Title spacing patch failed}{}}
\patchcmd{\endabstract}{\vspace*{12pt}}{\vspace*{0pt}}{}{\PackageError{arxiv}{Abstract spacing patch failed}{}}
\makeatother

\DeclareRobustCommand{\mainedit}[1]{\texorpdfstring{{\color{black}#1}}{#1}}

\hypersetup{pdftitle={Does Stronger CLIP Generalization Transfer to Zero-Shot Anomaly Detection?},pdfauthor={Jinwoo Jang, Jaehyuk Heo, Pilsung Kang}}
\DeclareRobustCommand{\supprevision}[1]{{\color{black}#1}}
\DeclareRobustCommand{\suppedit}[1]{{\color{black}#1}}

\usepackage{placeins}
\usepackage{multicol}
\newlength{\suppcolumnwidth}
\newsavebox{\suppgeometrybox}
\newsavebox{\suppcalibrationbox}
\newsavebox{\suppattentionbox}
\newsavebox{\suppdiscussionbox}

\begin{document}
\frenchspacing
\maketitle
% !TEX root = ../main.tex
\begin{abstract}
CLIP-based zero-shot anomaly detection (ZSAD) uses pretrained image--text representations to identify anomalous images and localize defects without training on target-domain data.
CLIP offers diverse pretrained backbones, but their AD performance is difficult to assess without target anomaly labels.
This motivates selecting backbones with stronger generalization \textcolor{black}{capability}, assuming that they also achieve better AD performance.
However, existing ZSAD methods have primarily focused on improving AD performance using specific backbones, leaving this assumption largely unexamined.
We term this cross-backbone rank correlation the \textit{Generalization--AD Trend} and show that existing ZSAD methods do not consistently exhibit a positive trend, with some even showing the opposite trend.
To address this inconsistency, we propose TrendAD to strengthen this rank correlation while improving AD performance.
TrendAD preserves CLIP's global image representation, recovers spatially informative final-layer patch features, and complements them with intermediate-layer features through closed-form orthogonal alignment.
\textcolor{black}{It} learns only separate text decision axes for \textcolor{black}{anomaly detection and localization} through lightweight prompt optimization using our Text-Axis Margin Loss.
Across nine CLIP ViT backbones and six AD datasets, TrendAD achieves the highest Spearman rank correlations among the compared methods \textcolor{black}{for anomaly detection (0.85) and localization (0.93)} while \textcolor{black}{attaining} competitive AD performance.
These results suggest that, with TrendAD, public benchmark performance can guide backbone selection in ZSAD without target anomaly labels.
Code will be available at \href{https://github.com/jinwwo/TrendAD}{github.com/jinwwo/TrendAD}.
\par
\end{abstract}

\suppressfloats[t]
% !TEX root = ../main.tex
\section{Introduction}

\textcolor{black}{Industrial} anomaly detection (AD) enables automated quality inspection \textcolor{black}{through image-level anomaly detection and pixel-level anomaly localization}.
Collecting training data for every new product or domain is often impractical, motivating zero-shot anomaly detection (ZSAD), which operates \textcolor{black}{without training on target domain data}.
CLIP~\cite{radford2021learning} is widely used in ZSAD to match images with text descriptions of normal and anomalous states using its pretrained image--text representations~\cite{jeong2023winclip,anomalyclip,aaclip,zhu2025faprompt,xu2026mrad,adaptclip}.

\begin{figure}[t]
    \centering
    \includegraphics[width=\columnwidth]{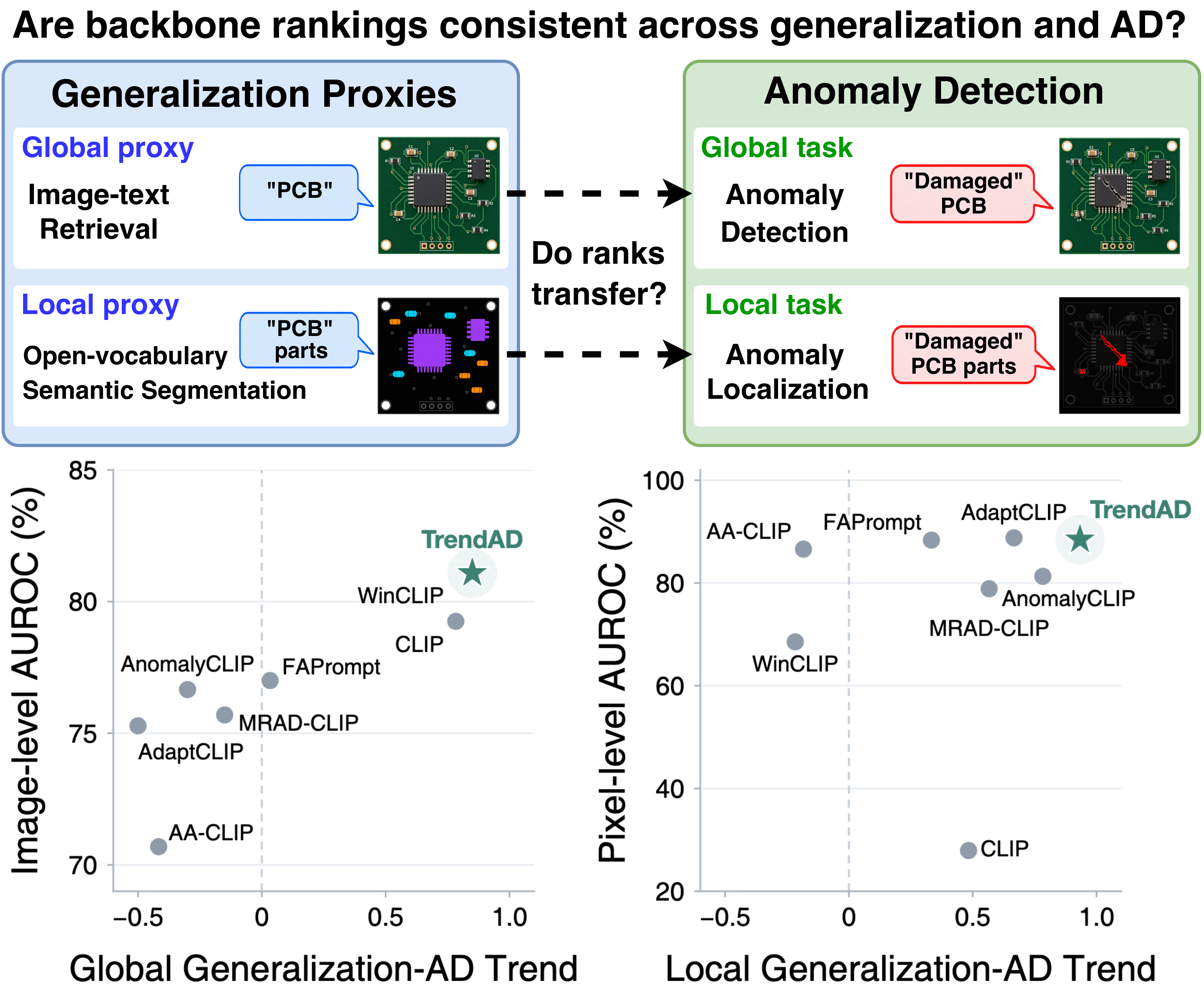}
    \caption{Generalization--AD Trend. Top, retrieval and OVSS serve as global and local generalization proxies, paired with anomaly detection and anomaly localization, respectively. Bottom, each marker represents a method evaluated across nine CLIP backbones and six AD datasets. The horizontal axis shows Spearman's correlation between generalization and AD rankings across backbones; the vertical axis shows mean AD AUROC. \mbox{TrendAD} achieves the highest rank correlations for both anomaly detection and anomaly localization with competitive AD performance.}
    \label{fig:intro-trend}
\end{figure}

CLIP offers pretrained backbones that differ in architecture and pretraining data~\cite{cherti2023scaling}, and those with stronger generalization \textcolor{black}{capability}, as reflected in public benchmark performance, are generally expected to perform better in ZSAD.
However, existing ZSAD methods have typically been evaluated using specific backbones~\cite{aaclip,xu2026mrad,anomalyclip,zhu2025faprompt}, leaving this assumption largely unexamined.
Understanding this relationship is particularly important for backbone selection in ZSAD, where target anomaly labels are unavailable for directly comparing candidate backbones by their AD performance.
This raises our central question: \textbf{\textit{Do pretrained backbones with stronger generalization \textcolor{black}{capability} also achieve better AD performance for a given ZSAD method?}}

To examine this question, we define the \textbf{\emph{Generalization--AD Trend}} as the rank relationship between generalization and AD performance across pretrained backbones.
To assess backbone generalization, we use separate global and local proxies relevant to \textcolor{black}{anomaly detection and localization}, respectively.
\textcolor{black}{Image--text retrieval serves as our global proxy because both retrieval and anomaly detection use global image representations for image--text matching~\cite{radford2021learning}.}
We use open-vocabulary semantic segmentation (OVSS) as our local proxy because both OVSS and \textcolor{black}{anomaly localization} require spatially discriminative patch representations aligned with text.
Following prior work~\cite{clearclip}, we apply the same training-free ClearCLIP procedure \textcolor{black}{to the CLIP ViT backbones}, enabling their patch representations to support OVSS.
We quantify the global and local Generalization--AD Trends using Spearman's rank correlation across backbones between the corresponding proxy scores and AD performance averaged over the target datasets.

Across nine CLIP ViT backbones and six AD datasets, we find that vanilla CLIP exhibits a strong positive global trend but a weaker local trend.
Existing CLIP-based ZSAD methods do not reliably strengthen both trends, with some even exhibiting negative rank correlations (Fig.~\ref{fig:intro-trend}).
These observations motivate a framework designed to strengthen global and local trends while improving AD performance, so that public benchmarks can provide a reliable basis for backbone selection.

\textcolor{black}{To this end, we propose \textbf{TrendAD}, which combines frozen visual features with constrained text-axis learning.}
First, \textbf{Spatial Feature Recovery (SFR)} preserves CLIP's global image representation for \textcolor{black}{anomaly detection} while recovering spatially informative final-layer patch features for \textcolor{black}{anomaly localization}.
Second, we propose \textbf{Universal Feature Alignment (UFA)} to complement the recovered final-layer features with intermediate-layer patch features through closed-form orthogonal alignment.
Finally, with these visual features fixed, we learn only separate global and local text decision axes through lightweight prompt optimization on labeled auxiliary anomaly data disjoint from the target dataset.
We introduce a \textbf{Text-Axis Margin Loss} that penalizes excessive deviation of the learned normal--anomaly decision axes from reference axes defined by fixed prompts for each backbone.

TrendAD achieves the highest global and local Spearman's rank correlations among the compared methods, at \textbf{0.85} and \textbf{0.93}, respectively.
It also attains competitive mean image- and pixel-level AUROCs of \textbf{81.08} and \textbf{88.46}.
\textcolor{black}{With a backbone selected using the two proxies, TrendAD achieves the smallest mean AUROC gaps to the best backbone for each target, at \textbf{0.95} and \textbf{1.38} percentage points for anomaly detection and localization, respectively.}
\textcolor{black}{Across an expanded set of 18 backbones spanning different pretraining sources, model sizes, and VLM families, TrendAD also achieves high global and local Spearman's rank correlations of \textbf{0.94} and \mainedit{\textbf{0.91}}, respectively.}
\textcolor{black}{With TrendAD, public benchmarks can guide backbone selection without target anomaly labels.}

Our main contributions are summarized below.
\begin{itemize}
\item We introduce the Generalization--AD Trend to examine the rank relationship between backbone generalization and AD performance at the global and local levels.
\item We systematically evaluate \textbf{nine CLIP backbones on six AD datasets} and show that existing CLIP-based ZSAD methods do not consistently preserve positive global and local trends, with some exhibiting negative rank correlations.
\item We propose \textbf{TrendAD}, which combines spatial feature recovery, closed-form feature alignment, and constrained text-axis learning without trainable visual adaptation. \textcolor{black}{It achieves the highest global and local rank correlations and lowest mean selection regret, while preserving positive trends across the expanded backbone set.}
\end{itemize}

\section{Related Work}

\begin{figure*}[!t]
    \centering
    \includegraphics[width=0.965\textwidth,keepaspectratio]{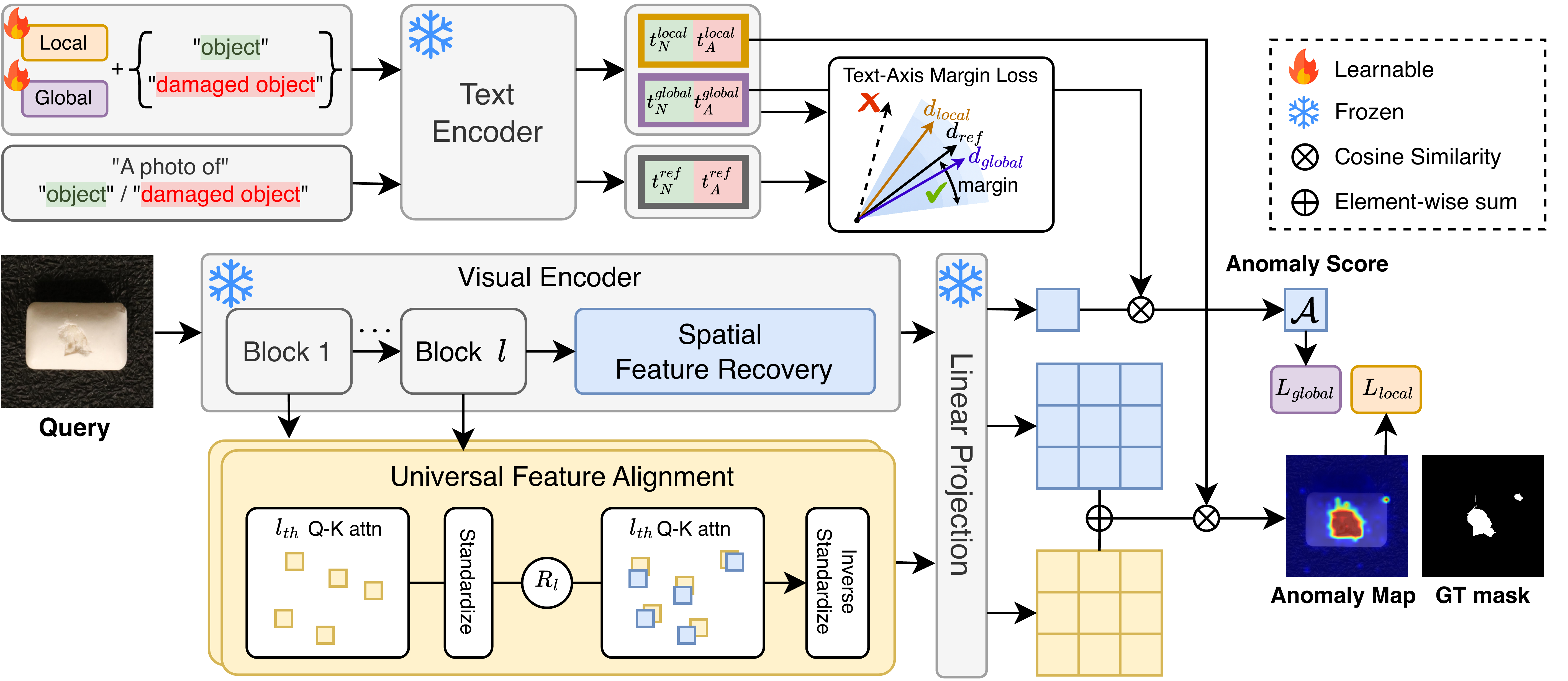}
\caption{Overview of TrendAD. Spatial Feature Recovery obtains spatially informative patch features from CLIP's final layer, while Universal Feature Alignment complements them with aligned intermediate-layer features. The visual features remain fixed, and only global and local prompts are optimized with Text-Axis Margin Loss.}
    \label{fig:method-overview}
\end{figure*}

\subsection{Vision--Language Models}
\textcolor{black}{CLIP learns a shared image--text embedding space via contrastive pretraining on web-scale image--caption pairs, enabling zero-shot recognition and image--text retrieval~\cite{radford2021learning}.
Building on this framework, OpenCLIP scaling studies show how model size, pretraining data scale, and training duration affect performance across diverse Vision Transformer (ViT) backbones~\cite{cherti2023scaling}.
DataComp, MetaCLIP, and DFN further examine the role of data curation and filtering~\cite{gadre2023datacomp,xu2024metaclip,fang2024dfn}.
Related VLM families extend this framework through additional objectives and supervision.
SLIP adds image self-supervision~\cite{mu2022slip}, CoCa combines contrastive and captioning objectives~\cite{yu2022coca}, and FG-CLIP uses detailed captions and region-level supervision~\cite{xie2025fgclip}.
These studies evaluate generalization on recognition, retrieval, and other vision--language tasks, leaving open whether global and dense generalization rankings transfer consistently to anomaly detection and localization.}

\subsection{Zero-Shot Anomaly Detection}
CLIP-based ZSAD detects anomalous images and localizes defects by comparing visual features with normal and anomalous text representations. WinCLIP~\cite{jeong2023winclip} pioneered this direction using manually designed prompt ensembles and window-level visual features. Subsequent methods use auxiliary anomaly data to adapt CLIP representations. {\color{black}AnomalyCLIP~\cite{anomalyclip} learns object-agnostic prompts, while GlocalCLIP~\cite{ham2024glocalclip} learns separate global and local prompts. FAPrompt~\cite{zhu2025faprompt} adapts fine-grained abnormality prompts using image-specific priors, while MRAD-CLIP~\cite{xu2026mrad} conditions normal and anomalous prompts on region priors guided by memory retrieval. AA-CLIP~\cite{aaclip} constructs anomaly-aware text anchors and aligns patch features through residual adapters, while AdaptCLIP~\cite{adaptclip} introduces adapters for visual and textual adaptation. We examine whether these adaptation strategies preserve the Generalization--AD Trend across backbones. To strengthen this relationship and improve AD performance, TrendAD avoids trainable visual adaptation and constrains prompt learning relative to fixed backbone-specific reference axes.}

\subsection{Open-Vocabulary Semantic Segmentation}
CLIP's image-level contrastive objective produces strong global representations but does not explicitly supervise spatial correspondence among patch tokens. This limitation has been extensively studied in open-vocabulary semantic segmentation (OVSS).
MaskCLIP~\cite{maskclip} bypasses the final attention weights and derives dense patch features directly from the value projection of CLIP's last attention layer.
CLIP Surgery~\cite{clipsurgery} introduces V--V consistent self-attention and a dual-path inference design to mitigate background-biased and noisy activation maps. SCLIP~\cite{sclip} reformulates attention using Q--Q and K--K similarities to improve spatial correspondence.
ClearCLIP~\cite{clearclip} further decomposes the final transformer block and shows that globally oriented residual features can obscure the spatially informative attention output. It consequently removes the final residual connection and FFN and uses attention-only self--self features for dense prediction. SC-CLIP~\cite{scclip} calibrates anomalous patch tokens and aggregates intermediate features to restore spatial consistency.
Motivated by these findings, SFR combines the standard \textcolor{black}{\texttt{[CLS]}} path with attention-only K--K patch inference. Unlike SC-CLIP's self-calibration and aggregation, UFA explicitly aligns intermediate features to the final SFR space with closed-form mappings that preserve geometry in standardized space before fusion.

\section{Method}

Figure~\ref{fig:method-overview} summarizes TrendAD, \textcolor{black}{which learns only text prompts while keeping both CLIP encoders frozen. Spatial Feature Recovery (SFR) recovers spatially informative patch features from CLIP's final layer while preserving the original \texttt{[CLS]} output. Universal Feature Alignment (UFA) complements the recovered final-layer features with intermediate-layer patch features through closed-form orthogonal alignment. Text-Axis Margin Loss penalizes excessive deviation of the learned normal--anomaly decision axes from reference axes defined by fixed prompts for each backbone.}

\subsection{Problem Formulation}

Let $\mathcal{B}=\{b_k\}_{k=1}^{K}$ be a set of pretrained CLIP backbones. \textcolor{black}{For each level $r\in\{G,L\}$}, let $g_b^r$ and $a_b^r$ denote the generalization score and target-averaged ZSAD performance of backbone $b$, respectively. \textcolor{black}{We define the global and local Generalization--AD Trends as}
\begin{equation}
    T^r=\rho_{\mathrm{S}}\!\left(
    \{g_b^r\}_{b\in\mathcal B},
    \{a_b^r\}_{b\in\mathcal B}\right),
    \qquad \textcolor{black}{r\in\{G,L\}}.
    \label{eq:generalization-ad-trend}
\end{equation}
\textcolor{black}{Here, $\rho_{\mathrm S}$ is Spearman's rank correlation. The global trend $T^G$ relates image--text retrieval scores to anomaly detection performance, while the local trend $T^L$ relates OVSS scores to anomaly localization performance. Our goal is to strengthen both trends while attaining competitive AD performance across backbones.}

TrendAD is fitted on a labeled auxiliary source dataset $\mathcal D_s$. For each image $x_i$ in a disjoint target dataset $\mathcal D_t$, model $f_b$ outputs an image-level anomaly score $s_i^I$ and a pixel-level anomaly map $S_i^P$. Target labels and masks are excluded from model fitting and inference and are used to compute the evaluation metrics and $T^r$.

\subsection{Spatial Feature Recovery}
\label{sec:dense-attention}

\textcolor{black}{SFR preserves the standard final-block \texttt{[CLS]} output for anomaly detection and constructs spatially informative patch features for anomaly localization.}

For the final-block projections $Q=[Q^{\mathrm{CLS}};Q^{\mathrm P}]$, $K=[K^{\mathrm{CLS}};K^{\mathrm P}]$, and $V$, where $\mathrm{CLS}$ and $\mathrm P$ index the \textcolor{black}{\texttt{[CLS]}} and patch rows, SFR sets $\widetilde Q=[Q^{\mathrm{CLS}};K^{\mathrm P}]$ and computes $X_{\mathrm{attn}}=\operatorname{Proj}_{o}[ \operatorname{softmax}(\widetilde QK^\top/\sqrt{d_h})V]$. Here, $d_h$ and $\operatorname{Proj}_{o}$ denote the attention-head dimension and output projection. \textcolor{black}{The \texttt{[CLS]} row retains Q--K attention, whereas the patch rows use K--K self--self attention to enhance the spatial coherence of patch representations. SFR extracts patch features before the final residual connection and FFN, as dominant residual channels reduce the discriminability of patch features and residual removal alters the input distribution expected by the pretrained FFN~\cite{clearclip}.} SFR produces
\begin{equation}
    X_{\mathrm{SFR}}^{\mathrm{CLS}}
    =X_{\mathrm{out}}^{\mathrm{CLS}},\qquad
    X_{\mathrm{SFR}}^{\mathrm{P}}
    =X_{\mathrm{attn}}^{\mathrm{P}}\textcolor{black}{,}
    \label{eq:denseattn-output}
\end{equation}
where $X_{\mathrm{out}}^{\mathrm{CLS}}$ is the \textcolor{black}{\texttt{[CLS]}} token after the final block. Both outputs are mapped to the shared image--text space by the frozen visual projection.

\subsection{Universal Feature Alignment}
\label{sec:ufa}

Intermediate ViT layers provide complementary visual cues but use feature bases incompatible with the final visual projection $W_v$. UFA therefore aligns their patch features to the final SFR space before fusion.

\paragraph{Geometry-preserving alignment.}
Let $\mathcal D_s^N\subset\mathcal D_s$ denote a calibration set of $N_c$ source-normal images $\{I_n\}_{n=1}^{N_c}$. For each image $I_n$, we sample spatial patch indices $\Omega_n$ and denote the standard Q--K attention patch-feature matrix before the residual connection and FFN of layer $l\in\mathcal L$ by $F_l(I_n)$. We concatenate the selected rows as
\begin{equation}
    X_l=\big[
    F_l(I_1)[\Omega_1,:];\ldots;
    F_l(I_{N_c})[\Omega_{N_c},:]
    \big].
    \label{eq:ufa-calibration-matrix}
\end{equation}
Using the same images and patch indices, we form $X_{\mathrm{SFR}}^{\mathrm{P}}$ as the paired matrix of final SFR patch features. Both matrices lie in $\mathbb{R}^{M\times d_v}$, where $M=\sum_n|\Omega_n|$ and $d_v$ is the visual hidden dimension. Rather than fitting trainable visual adapters, UFA standardizes these features and applies Orthogonal Procrustes alignment~\cite{schonemann1966generalized}.
\begin{equation}
    \begin{aligned}
        \hat X_l&=(X_l-\mu_l)\oslash\sigma_l,\\
        \hat X_{\mathrm{SFR}}^{\mathrm{P}}
        &=(X_{\mathrm{SFR}}^{\mathrm{P}}-\mu_{\mathrm{SFR}})
        \oslash\sigma_{\mathrm{SFR}}.
    \end{aligned}
    \label{eq:ufa-standardization}
\end{equation}
The layer-wise mapping is
\begin{equation}
    R_l=\arg\min_{R^\top R=I}
    \left\|\hat X_lR-\hat X_{\mathrm{SFR}}^{\mathrm{P}}\right\|_F^2\textcolor{black}{,}
    \label{eq:ufa-procrustes}
\end{equation}
where $(\mu_l,\sigma_l)$ and $(\mu_{\mathrm{SFR}},\sigma_{\mathrm{SFR}})$ are coordinate-wise statistics from the paired source patches and $\oslash$ denotes element-wise division. Given $\hat X_l^\top\hat X_{\mathrm{SFR}}^{\mathrm{P}}=U_l\Sigma_lV_l^\top$, the closed-form solution is $R_l=U_lV_l^\top$. Its orthogonality preserves geometry in the standardized space.

\paragraph{Mapping and fusion.}
For a query image, the fitted transformation maps an intermediate feature to the final SFR coordinates
\begin{equation}
    \tilde x_{l,i}=
    \left(((x_{l,i}-\mu_l)\oslash\sigma_l)R_l\right)
    \odot\sigma_{\mathrm{SFR}}+\mu_{\mathrm{SFR}}\textcolor{black}{,}
    \label{eq:ufa-map}
\end{equation}
where $\odot$ restores the final-space scale and mean. For each layer, we average the post-alignment cosine similarity between paired intermediate and final SFR features and normalize these averages across layers to sum to one, yielding $w_l$. After the frozen projection $\phi(h)=\operatorname{normalize}(\operatorname{LN}_{\mathrm{post}}(h)W_v)$, the aligned features are fused with the final SFR patch $x_{\mathrm{SFR},i}=[X_{\mathrm{SFR}}^{\mathrm{P}}]_i$
\begin{equation}
    z_{\mathrm{UFA},i}=\operatorname{normalize}\!\left(
    \phi(x_{\mathrm{SFR},i})
    +\sum_{l\in\mathcal{L}}w_l\phi(\tilde x_{l,i})\right).
    \label{eq:ufa-fusion}
\end{equation}
This weighting favors layers more consistent with the final SFR space. UFA modifies only the pixel-level representation.

\begingroup
\begin{table*}[t]\centering\fontsize{8.5}{10}\selectfont
\captionsetup{font=small}
\renewcommand{\arraystretch}{0.90}
\setlength{\tabcolsep}{2.4pt}
\captionsetup{position=top}
\captionsetup{font={small,color=black},labelfont={color=black}}
\caption{Anomaly detection and localization results across nine CLIP ViT backbones and six datasets. Best and second-best results are bold and underlined, respectively. Dataset entries average AUROC (\%) over backbones; Mean averages over datasets. Trend ($\rho$) correlates retrieval/OVSS scores with each backbone's mean detection/localization AUROC, respectively. Regret is the mean AUROC gap between the proxy-selected backbone and the oracle chosen separately for each method, target, and task, in percentage points.}
\label{tab:avg-best-auroc-comparison}
\begin{tabular*}{0.96\textwidth}{@{\extracolsep{\fill}}cccccccccc}\toprule
\raisebox{6pt}{\textbf{Task}} & \raisebox{6pt}{\textbf{Datasets}} & \shortstack[c]{\strut\textbf{CLIP}\\[-0.35ex]{\footnotesize\strut ICML 2021}} & \shortstack[c]{\strut\textbf{WinCLIP}\\[-0.35ex]{\footnotesize\strut CVPR 2023}} & \shortstack[c]{\strut\textbf{AnomalyCLIP}\\[-0.35ex]{\footnotesize\strut ICLR 2024}} & \shortstack[c]{\strut\textbf{AA-CLIP}\\[-0.35ex]{\footnotesize\strut CVPR 2025}} & \shortstack[c]{\strut\textbf{FAPrompt}\\[-0.35ex]{\footnotesize\strut ICCV 2025}} & \shortstack[c]{\strut\textbf{MRAD-CLIP}\\[-0.35ex]{\footnotesize\strut ICLR 2026}} & \shortstack[c]{\strut\textbf{AdaptCLIP}\\[-0.35ex]{\footnotesize\strut AAAI 2026}} & \shortstack[c]{\strut\textbf{TrendAD}\\[-0.35ex]{\footnotesize\strut Ours}} \\
\midrule
\multirow{9}{*}{\shortstack{Image-level\\AUROC}} & MVTec-AD & 82.27 & \underline{82.31} & 80.46 & 71.53 & 81.14 & 79.48 & 78.21 & \textbf{83.63} \\
 & VisA & \underline{71.41} & 71.40 & 68.11 & 70.12 & 70.66 & 67.67 & 70.10 & \textbf{73.40} \\
 & BTAD & 83.07 & 83.27 & 82.49 & 75.26 & \underline{85.01} & 75.83 & 81.28 & \textbf{87.33} \\
 & DTD-Syn. & 83.26 & \underline{83.31} & 78.90 & 68.46 & 76.93 & 80.70 & 75.57 & \textbf{84.05} \\
 & DAGM & 91.26 & \underline{91.30} & 86.58 & 76.49 & 84.64 & 88.50 & 83.18 & \textbf{92.11} \\
 & Real-IAD & 63.90 & \underline{63.92} & 63.43 & 62.29 & 63.63 & 61.99 & 63.35 & \textbf{65.99} \\
\cmidrule(lr){2-10}
 & Mean & 79.20 & \underline{79.25} & 76.66 & 70.69 & 77.00 & 75.70 & 75.28 & \textbf{81.08} \\
 & Trend ($\rho$) $\uparrow$ & \underline{0.78} & \underline{0.78} & -0.30 & -0.42 & 0.03 & -0.15 & -0.50 & \textbf{0.85} \\
 & Regret $\downarrow$ & 1.49 & \underline{1.48} & 8.40 & 7.99 & 4.24 & 5.19 & 7.34 & \textbf{0.95} \\
\midrule
\multirow{9}{*}{\shortstack{Pixel-level\\AUROC}} & MVTec-AD & 29.37 & 64.90 & 80.83 & 83.38 & 86.80 & 76.78 & \underline{87.18} & \textbf{87.66} \\
 & VisA & 37.33 & 66.14 & 89.28 & \textbf{93.81} & 92.52 & 92.30 & 92.01 & \underline{93.37} \\
 & BTAD & 36.35 & 68.94 & 81.22 & 88.55 & \textbf{90.88} & 78.67 & \underline{90.32} & 88.35 \\
 & DTD-Syn. & 20.61 & 66.44 & 81.91 & 84.32 & 87.23 & 74.53 & \textbf{88.01} & \underline{87.96} \\
 & DAGM & 23.20 & 82.11 & 72.42 & 78.44 & \underline{82.58} & 73.24 & \textbf{84.19} & 82.01 \\
 & Real-IAD & 20.68 & 62.71 & 82.09 & \underline{91.04} & 90.04 & 77.78 & 91.03 & \textbf{91.45} \\
\cmidrule(lr){2-10}
 & Mean & 27.92 & 68.54 & 81.29 & 86.59 & 88.34 & 78.88 & \textbf{88.79} & \underline{88.46} \\
 & Trend ($\rho$) $\uparrow$ & 0.48 & -0.22 & \underline{0.78} & -0.18 & 0.33 & 0.57 & 0.67 & \textbf{0.93} \\
 & Regret $\downarrow$ & 13.72 & 9.90 & 2.10 & 20.50 & 2.65 & \underline{1.50} & 2.92 & \textbf{1.38} \\
\bottomrule\end{tabular*}
\end{table*}
\endgroup

\subsection{Text-Axis-Constrained Prompt Learning}
\label{sec:prompt-learning}

\textcolor{black}{With the visual features obtained through SFR and UFA fixed,} we optimize only textual context tokens to adapt the normal--anomaly decision boundaries while keeping both CLIP encoders frozen.

\paragraph{Global--local prompts.}
Because image-level detection and pixel-level localization involve distinct objectives, we learn separate text axes for the global and local branches. For each branch $q\in\{\mathrm{global},\mathrm{local}\}$, independent normal and anomaly context tokens $V_N^q,V_A^q\in\mathbb{R}^{n_q\times d_t}$ form
\begin{equation}
    p_N^q=[V_N^q]\,[\text{object}],
    \quad
    p_A^q=[V_A^q]\,[\text{damaged object}].
    \label{eq:glocal-prompts}
\end{equation}
The frozen text encoder yields unit-normalized prototypes $(t_N^q,t_A^q)$, and a two-class softmax over their cosine similarities to a visual feature $z$, using the frozen temperature $\tau$, \textcolor{black}{gives the anomaly score $\mathcal A^q(z)$. The global branch scores the \texttt{[CLS]} feature to obtain an image-level anomaly score, while the local branch scores each fused patch feature to form an anomaly map.}

\paragraph{Text-axis margin loss.}
\textcolor{black}{Unconstrained prompt optimization may cause excessive shifts in each backbone's normal--anomaly decision axes, weakening the relationship between generalization and AD performance.} \textcolor{black}{For each backbone, we obtain reference prototypes $(t_N^{\mathrm{ref}},t_A^{\mathrm{ref}})$ from fixed normal and anomaly prompts. The reference axis and the learned decision axis for branch $q$ are defined as}
\begin{equation}
    d_{\mathrm{ref}}
    =\operatorname{normalize}(t_A^{\mathrm{ref}}-t_N^{\mathrm{ref}}),
    \quad
    d_q=\operatorname{normalize}(t_A^q-t_N^q).
    \label{eq:text-axes}
\end{equation}
Our Text-Axis Margin Loss penalizes excessive deviation of the learned decision axes from the reference
\begin{equation}
    \mathcal{L}_{\mathrm{margin}}
    =\sum_q
    \max\!\left(0,\,
    m-\operatorname{cos}(d_q,d_{\mathrm{ref}})\right),
    \label{eq:anchor-loss}
\end{equation}
where $m$ is the cosine similarity threshold. We denote the image-level cross-entropy loss by $\mathcal L_{\mathrm{global}}$ and the sum of the pixel-level focal~\cite{lin2017focal} and Dice~\cite{milletari2016vnet} losses by $\mathcal L_{\mathrm{local}}$. The complete objective is
\begin{equation}
    \mathcal{L}_{\mathrm{total}}
    =\lambda_{\mathrm{global}}\mathcal{L}_{\mathrm{global}}
    +\lambda_{\mathrm{local}}\mathcal{L}_{\mathrm{local}}
    +\lambda_M\mathcal{L}_{\mathrm{margin}}.
    \label{eq:prompt-learning-objective}
\end{equation}
The task objectives follow AnomalyCLIP~\cite{anomalyclip}. The margin term compares each backbone only with its own reference axis and uses neither proxy scores nor rank supervision.

\subsection{Training and Inference}

Using $\mathcal D_s$, we fit the UFA statistics, layer-wise mappings $R_l$, and fusion weights $w_l$ from source-normal images and optimize only the global and local context tokens with source labels and masks. Both CLIP encoders and all visual features remain frozen. At inference, all fitted UFA components and the global and local prototypes remain fixed and score the \textcolor{black}{\texttt{[CLS]}} and \textcolor{black}{fused patch features}, respectively, without target-domain adaptation.

% !TEX root = ../main.tex
\flushbottom
\pretolerance=-1
\hyphenpenalty=20
\section{Experiments}

\subsection{Experimental Setup}

\paragraph{\mbox{Datasets and backbones.}}
We evaluate on MVTec-AD~\cite{bergmann2019mvtec}, VisA~\cite{zou2022spot}, BTAD~\cite{mishra2021vtadl}, DTD-Synthetic~\cite{aota2023zeroshot}, DAGM~\cite{wieler2007weakly}, and Real-IAD~\cite{wang2024realiad}. \textcolor{black}{Main results use all six datasets, while ablation studies use the five datasets excluding Real-IAD.} \textcolor{black}{To examine the Generalization--AD Trend across variations in architecture and pretraining, we evaluate a $3\times3$ set of CLIP ViT backbones. Each of ViT-B/32, ViT-B/16, and ViT-L/14 is paired with OpenAI, LAION-400M, and LAION-2B checkpoints~\cite{cherti2023scaling}.} \mainedit{Supplementary Sec.~E.1 lists checkpoints for the nine backbones used in the main experiments and the additional backbones.}

\paragraph{\mbox{Evaluation metrics.}}
We use class-macro-averaged AUROC at the image and pixel levels for the main evaluation and trend analysis. \textcolor{black}{The Generalization--AD Trend is measured by Spearman's rank correlation ($\rho$) \textcolor{black}{across backbones}.} Image-level generalization is represented by mean bidirectional Recall@5 on Flickr30K and COCO~\cite{young2014flickr30k,lin2014coco}, while pixel-level generalization uses mean OVSS mIoU on VOC20, Cityscapes, ADE20K, and Pascal Context~\cite{everingham2010pascal,cordts2016cityscapes,zhou2017ade20k,mottaghi2014pascalcontext}. \textcolor{black}{We use the same training-free ClearCLIP inference~\cite{clearclip} \mainedit{for ViT backbones} to ensure consistent OVSS evaluation.} \mainedit{For proxy-guided backbone selection, we choose the model with the best mean retrieval/OVSS rank. Regret is its AUROC gap to the best candidate (oracle) for each method, target, and task.} \textcolor{black}{Mean AUROC and regret are computed with equal weight across the six target datasets.} \mainedit{Image-level AP and pixel-level AUPRO for the five datasets are reported in Supplementary Sec.~D.1, and backbone-selection results in Sec.~D.3.}

\paragraph{\mbox{Competing methods.}}
We select representative CLIP-based ZSAD methods and evaluate each across all nine backbones under the same cross-dataset protocol. \textcolor{black}{We compare vanilla CLIP~\cite{radford2021learning} and the training-free WinCLIP~\cite{jeong2023winclip} with five auxiliary-training methods including AnomalyCLIP~\cite{anomalyclip}, AA-CLIP~\cite{aaclip}, FAPrompt~\cite{zhu2025faprompt}, MRAD-CLIP~\cite{xu2026mrad}, and AdaptCLIP~\cite{adaptclip}.} Using official code, we retrain every trainable baseline for all nine backbones.

\paragraph{\mbox{Implementation details.}}
\textcolor{black}{MVTec-AD is the source for VisA; VisA is the source for all other targets.} Target samples are not used for model fitting or target-domain adaptation. For each backbone, UFA samples 20 normal images per source class and 256 spatial indices per image. These feature pairs are pooled across source classes to fit one mapping per intermediate layer. The global and local prompts each contain 12 learnable context tokens and are optimized for 15 epochs using AdamW~\cite{loshchilov2019decoupled} with a learning rate of $10^{-4}$. We use $\lambda_{\mathrm{global}}=1$, $\lambda_{\mathrm{local}}=4$, $\lambda_M=0.25$, and $m=0.85$ across all datasets and backbones. All methods use a resolution of 518 without Gaussian smoothing. Image-level evaluation uses global/\textcolor{black}{\texttt{[CLS]}} scores, while pixel-level evaluation uses dense patch scores, except that WinCLIP retains its native multi-scale window aggregation. \textcolor{black}{Implementation details for the additional backbones are provided in Supplementary Sec.~E.1. Sensitivity analyses for $\lambda_M$ and $m$ are provided in Supplementary Secs.~G.1 and~G.2, respectively.}

\subsection{Overall Performance and Trend Preservation}

Table~\ref{tab:avg-best-auroc-comparison} compares AD performance, cross-backbone trend preservation, and proxy-guided backbone-selection regret across six datasets. \textcolor{black}{TrendAD achieves the highest Spearman correlations of 0.85 and 0.93 at the image and pixel levels, exceeding the best compared baselines by 0.07 and 0.15, respectively. Several baselines achieve competitive average AUROC, yet their weak or negative correlations indicate that stronger generalization capability does not reliably yield better AD performance.}

\textcolor{black}{TrendAD achieves the highest image-level AUROC on all six datasets (mean 81.08) and the second-highest mean pixel-level AUROC (88.46). Proxy-guided selection yields the lowest mean regret of 0.95 and 1.38 AUROC percentage points for detection and localization, respectively. These results support effective backbone selection without target anomaly labels while retaining competitive AD performance. Supplementary Secs.~D.3 and~D.4 report backbone-wise proxy scores and AD results, respectively.}

\begin{figure}[!t]
    \centering
    \includegraphics[width=\columnwidth]{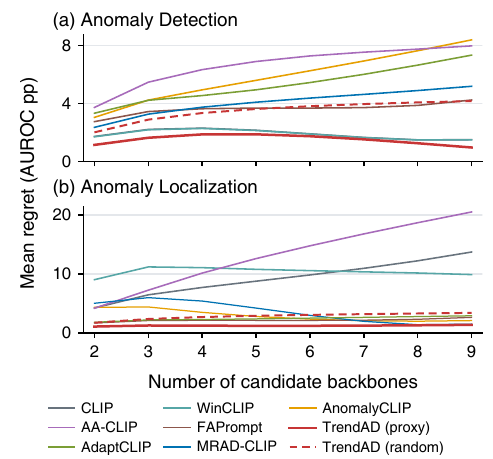}
    \captionsetup{font={small,color=black},labelfont={color=black},skip=0.5em}
    \caption{Backbone-selection regret over 502 subsets of 2--9 candidates, averaged by size across six targets. Solid: proxy-guided; dashed red: TrendAD (random). Ties are averaged.}
    \label{fig:candidate-set-robustness}
\end{figure}

{\color{black}
\subsection{Robustness to the Candidate Set}

We examine the robustness of proxy-guided backbone selection to changes in candidate-set size and composition. We evaluate all 502 subsets of 2--9 backbones from the nine candidates. Within each subset, we re-rank the candidates using the generalization proxies and measure regret relative to the best-performing AD backbone (oracle).

Figure~\ref{fig:candidate-set-robustness} shows that TrendAD achieves the lowest mean regret at every candidate-set size for both anomaly detection and localization. Its proxy-guided selection also consistently outperforms uniform random selection, indicating that the proxies provide useful guidance across different candidate sets.
}

\begingroup
\color{black}
\subsection{\mainedit{Beyond the Main Backbone Set}}
\label{sec:expanded-trend}

\setcounter{topnumber}{1}
\suppressfloats[t]
\begin{figure}[t]
    \centering
    \includegraphics[width=\columnwidth]{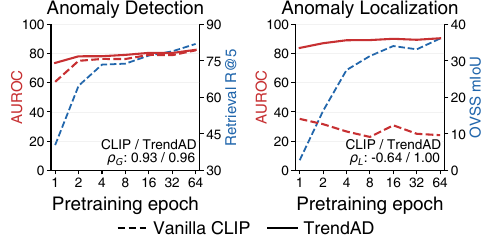}
    \captionsetup{font={small,color=black},labelfont={color=black},skip=0.5em}
    \caption{ViT-B/16--LAION-400M checkpoint trends. Left/right axes show six-target mean AUROC/proxy scores. Dashed/solid AUROC curves denote Vanilla CLIP/TrendAD. $\rho_G$/$\rho_L$ denote global/local trends. Scores are percentages; stage-wise details are in Supplementary Sec.~E.3.}
    \label{fig:checkpoint-trend}
\end{figure}

We evaluate whether TrendAD preserves positive Gen\-er\-al\-iza\-tion--AD Trends across pretraining stages and a broader range of backbones.
For the additional backbones, we use the same experimental settings as for the nine main backbones.

Figure~\ref*{fig:checkpoint-trend} compares seven pretraining checkpoints of the same ViT-B/16--LAION-400M backbone, spanning epochs 1--64. TrendAD \mainedit{raises the global trend from 0.93 to 0.96 and the local trend from $-0.64$ to 1.00}.

Table~\ref*{tab:backbone-expansion} \mainedit{extends the nine backbones used in the main experiments} with additional
pretraining sources for the same architectures, smaller (ViT-T and ViT-S)
and larger (ViT-H) models, and VLM families with different pretraining
objectives and supervision~\mainedit{\cite{yu2022coca,mu2022slip,xie2025fgclip}}. Across this broader and more diverse set of
18 backbones, TrendAD achieves global and local trends of \mainedit{0.94 and 0.91},
supporting its applicability \mainedit{beyond the nine backbones used in the main experiments}. Specific
models, checkpoints, and architecture-specific implementations are
detailed in Supplementary Sec.~E.1.

\begin{table}[t]
\centering
\color{black}
\arrayrulecolor{black}
\captionsetup{font={small,color=black},labelfont={color=black}}
\small
\setlength{\tabcolsep}{3pt}
\renewcommand{\arraystretch}{1.03}
\captionsetup{position=top}
\caption{Generalization--AD Trends under cumulative backbone expansion. Parentheses indicate initial or added backbone counts; $N$ is cumulative. Correlations use mean AUROC over \mainedit{six targets}. Backbone and implementation details are provided in Supplementary Sec.~E.1.}
\label{tab:backbone-expansion}
\begin{tabular*}{\columnwidth}{@{\extracolsep{\fill}}lccc@{}}
\toprule
Backbone additions & $N$ & Global $\rho$ & Local $\rho$ \\
\midrule
\mainedit{Main experiments (9)} & 9 & \mainedit{0.85} & \mainedit{0.93} \\
+ Pretraining sources (3) & 12 & \mainedit{0.89} & \mainedit{0.88} \\
+ Model sizes (3) & 15 & \mainedit{0.94} & \mainedit{0.89} \\
+ VLM families (3) & 18 & \mainedit{0.94} & \mainedit{0.91} \\
\bottomrule
\end{tabular*}

\end{table}

{\color{black}\begingroup \ifdefined\previewexperimenttables \renewcommand{\thetable}{10} \fi
\begin{table*}[t]
\centering
\small
\setlength{\tabcolsep}{0.9pt}
\renewcommand{\arraystretch}{0.90}
\captionsetup{position=top}
\caption{Stage-wise analysis across nine CLIP ViT backbones and five datasets. AUROC, variances, and Cohen's $d$ are macro-averaged over backbones and datasets; trends are cross-backbone Spearman correlations between proxy scores and five-dataset mean AUROC. N/AN Var. denotes mean coordinate variance, $\operatorname{tr}(\operatorname{Cov}(z))/D$, of normal/anomalous projected patch features $z\in\mathbb{R}^{D}$, scaled by $10^4$. I/P $d$ denotes Cohen's $d$~\cite{cohen1988statistical} along the image/pixel text axis.}
\label{tab:covariance-average}
\begin{tabular*}{\textwidth}{@{\extracolsep{\fill}}>{\centering\arraybackslash}m{0.78in}*{2}{>{\centering\arraybackslash}m{0.61in}}*{2}{>{\centering\arraybackslash}m{0.80in}}*{4}{>{\centering\arraybackslash}m{0.61in}}@{}}
\toprule
\multirow{2}{*}{\textbf{Setting}} & \multicolumn{2}{c}{\textbf{AD Performance}} & \multicolumn{2}{c}{\textbf{Generalization--AD Trend ($\rho$)} $\uparrow$} & \multicolumn{2}{c}{\textbf{Visual Feature Geometry}} & \multicolumn{2}{c}{\textbf{Text-axis Separation}} \\
\cmidrule(lr){2-3}\cmidrule(lr){4-5}\cmidrule(lr){6-7}\cmidrule(lr){8-9}
 & \textbf{I-AUROC} & \textbf{P-AUROC} & \textbf{Global Trend} & \textbf{Local Trend} & \textcolor{black}{\textbf{N Var.}} $\downarrow$ & \textcolor{black}{\textbf{AN Var.}} $\downarrow$ & \textbf{I $d$} $\uparrow$ & \textbf{P $d$} $\uparrow$ \\
\midrule
CLIP & 82.3 & 29.4 & 0.78 & 0.43 & 7.20 & 7.76 & 1.56 & -0.53 \\
+SFR & 82.3 & 81.1 & 0.78 & 0.73 & 2.23 & 2.40 & 1.56 & 0.92 \\
+UFA & 82.3 & 85.0 & 0.78 & 0.77 & \best{1.15} & \best{1.18} & 1.56 & 1.11 \\
+PL & \best{84.1} & \best{87.9} & \best{0.92} & \best{0.97} & \best{1.15} & \best{1.18} & \best{1.69} & \best{1.28} \\
\bottomrule
\end{tabular*}

\end{table*}
\endgroup
}
\endgroup

\subsection{Understanding Trend Preservation}

\begingroup
\color{black}
Table~\ref{tab:covariance-average} examines how visual feature construction and text-axis learning affect AD performance and cross-backbone trends. SFR preserves the global path, leaving detection AUROC and the global trend unchanged at 82.3 and 0.78, while raising localization AUROC from 29.4 to 81.1 and the local trend from 0.43 to 0.73. Normal and anomalous \textcolor{black}{mean variances} decrease, while pixel-level Cohen's $d$ rises from $-0.53$ to 0.92. Together with the AUROC gain, these changes suggest improved spatial discrimination rather than mere feature collapse.

UFA further reduces the \textcolor{black}{mean variances} and increases pixel-level Cohen's $d$ to 1.11, alongside improvements in localization AUROC and the local trend to 85.0 and 0.77. Prompt learning leaves the visual features fixed but raises image- and pixel-level Cohen's $d$ to 1.69 and 1.28 and the global and local trends to 0.92 and 0.97. These results support complementary roles for spatial feature construction and text-axis learning in strengthening cross-backbone trends. Representative patch-score distributions are provided in Supplementary Sec.~F.5.
\par
\endgroup

\setcounter{topnumber}{2}
\subsection{Ablation Studies}
\label{sec:ablation-studies}

\paragraph{Spatial Feature Recovery.}
\textcolor{black}{An ablation of final-layer patch attention variants in Supplementary Sec.~F.2} shows that K--K achieves the strongest local trend (0.73) with competitive P-AUROC (81.1), whereas V--V attains 82.7 P-AUROC with a local trend of only 0.12.

\paragraph{Universal Feature Alignment.}
Table~\ref{tab:ufa-performance-geometry} compares the intermediate feature used by UFA in terms of pixel-level performance, the local trend, and geometry preservation. K--K yields the highest P-AUROC of 85.9, but its local trend is 0.58. Full block outputs also weaken both the local trend and geometry preservation. In contrast, Q--K achieves a competitive P-AUROC of 85.0 and the strongest local trend of 0.77. It preserves pairwise affinity and local neighborhoods, and \textcolor{black}{alignment increases its mean cosine similarity to the final SFR patch features from 0.06 to 0.88.} These results show that maximizing absolute localization accuracy alone does not ensure trend preservation. Among the evaluated variants, UFA-QK combines competitive P-AUROC with the strongest local trend and low geometric distortion. Additional geometry and calibration ablations are provided in \textcolor{black}{\mbox{Supplementary Sec.~F.3.}}

\begingroup
\ifdefined\previewexperimenttables
\renewcommand{\thetable}{3}
\fi
\begin{table}[t]
\centering
\small
\setlength{\tabcolsep}{3pt}
\renewcommand{\arraystretch}{1.04}
\captionsetup{position=top}
\captionsetup{font={small,color=black},labelfont={color=black}}
\caption{UFA ablation on nine CLIP ViT backbones and five datasets. QK/KK use attention-only Q--K/K--K outputs; FF retains residuals and FFN. Cosine sim. compares paired intermediate/final SFR patch features before/after alignment. Geometry metrics average intermediate layers, both source fits, and backbones.}
\label{tab:ufa-performance-geometry}
\begin{tabular*}{\columnwidth}{@{\extracolsep{\fill}}lccc@{}}
\toprule
\textbf{Metric} & \textbf{UFA-QK} & \textbf{UFA-KK} & \textbf{UFA-FF} \\
\midrule
P-AUROC & 85.0 & \best{85.9} & 85.3 \\
Local Trend ($\rho$) $\uparrow$ & \best{0.77} & 0.58 & 0.62 \\
\midrule
Affinity $\rho$ $\uparrow$ & \best{0.92} & \best{0.92} & 0.78 \\
Affinity L1 $\downarrow$ & \best{0.15} & 0.16 & 0.34 \\
kNN overlap $\uparrow$ & \best{0.90} & \best{0.90} & 0.70 \\
\midrule
Cosine sim. (pre) & 0.06 & 0.07 & -0.10 \\
Cosine sim. (post) $\uparrow$ & \best{0.88} & \best{0.88} & 0.82 \\
\bottomrule
\end{tabular*}

\end{table}
\endgroup

\paragraph{Prompt Design and Text-Axis Margin Loss.}
Table~\ref{tab:prompt-ablation} compares global--local and shared prompt axes with and without Text-Axis Margin Loss. For global--local prompts, removing the margin lowers image-level AUROC from 84.1 to 81.8 and the global trend from 0.92 to 0.57, with pixel-level AUROC nearly unchanged, showing its importance to the global branch. With the margin, shared prompts raise image-level AUROC from 84.1 to 84.5 and match the global--local pixel-level AUROC of 87.9, but lower the global and local trends by 0.17 and 0.07, respectively. Thus, the complete global--local design prioritizes cross-backbone rank consistency, particularly at the image level, while retaining competitive AUROC in both tasks. \textcolor{black}{Supplementary Secs.~G.1 and~G.2 report loss-weight and cosine-margin ablations, \mbox{respectively.}}

\begingroup
\ifdefined\previewexperimenttables
\renewcommand{\thetable}{8}
\fi
\begin{table}[!t]
\centering
\small
\setlength{\tabcolsep}{1.2pt}
\captionsetup{position=top}
\captionsetup{font={small,color=black},labelfont={color=black}}
\caption{Prompt and margin-loss ablations on nine CLIP ViT backbones and five datasets. Global--local uses separate detection/localization axes; Shared uses one. All use SFR+UFA-QK. $-\mathcal{L}_{\mathrm{margin}}$ removes \mbox{Text-Axis Margin Loss.}}
\label{tab:prompt-ablation}
\begin{tabular*}{\columnwidth}{@{\extracolsep{\fill}}cccccc@{}}
\toprule
\multirow{2}{*}{\textbf{Prompt}} &
\multirow{2}{*}{\textbf{Setting}} &
\multicolumn{2}{c}{\textbf{Image-level}} &
\multicolumn{2}{c}{\textbf{Pixel-level}} \\[-0.35ex]
\cmidrule(lr){3-4}\cmidrule(lr){5-6}
& & \textbf{AUROC} & \textbf{Trend ($\rho$)} & \textbf{AUROC} & \textbf{Trend ($\rho$)} \\
\midrule
\multirow{2}{*}{Global--local}
& TrendAD & \best{84.1} & \best{0.92} & \best{87.9} & \best{0.97} \\
& $-\mathcal{L}_{\mathrm{margin}}$ & 81.8 & 0.57 & 87.8 & 0.95 \\
\midrule
\multirow{2}{*}{Shared}
& TrendAD & \best{84.5} & \best{0.75} & \best{87.9} & 0.90 \\
& $-\mathcal{L}_{\mathrm{margin}}$ & 83.3 & 0.62 & 87.3 & \best{0.93} \\
\bottomrule
\end{tabular*}

\end{table}
\endgroup

\subsection{Qualitative Results}

\begin{figure}[!t]
    \centering
    \includegraphics[width=0.96\columnwidth]{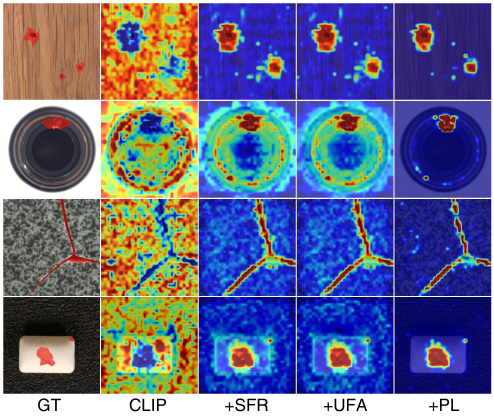}
    \captionsetup{belowskip=-6pt}
\caption{Qualitative localization after successive TrendAD stages on representative MVTec-AD and VisA samples. The first column shows the input with ground-truth defects overlaid in red. From left to right, the remaining columns begin with CLIP and cumulatively add SFR, UFA, and prompt learning.}
    \label{fig:qualitative-progression}
\end{figure}

Figure~\ref{fig:qualitative-progression} visualizes how anomaly maps evolve across successive TrendAD stages. Vanilla CLIP produces diffuse responses over both anomalous and normal regions. SFR makes the responses more spatially selective, while UFA incorporates complementary intermediate-layer evidence. With the fused visual features fixed, prompt learning further suppresses responses on normal regions and concentrates activation around the annotated defects. Additional backbone-wise qualitative comparisons are provided in Supplementary Sec.~I.

\section{Conclusion}

\textcolor{black}{\textcolor{black}{We introduced the Generalization--AD Trend to examine whether CLIP backbones with stronger generalization capability also achieve better ZSAD performance.} \textcolor{black}{Our evaluation of nine CLIP ViT backbones on six AD datasets shows that existing CLIP-based ZSAD methods do not consistently exhibit positive global and local trends.}}

\textcolor{black}{\textcolor{black}{TrendAD addresses this inconsistency through spatial feature recovery, universal feature alignment, and constrained text-axis learning with both CLIP encoders frozen. It achieves the highest global and local Spearman's rank correlations (0.85 and 0.93) among the compared methods, while attaining competitive AD performance. Its proxy-guided selection yields the lowest mean regret at every evaluated candidate-set size, and positive trends persist across the expanded set of 18 backbones.} These results suggest that, with TrendAD, performance on public benchmarks can serve as a practical criterion for backbone selection without target anomaly labels.}

\paragraph{Limitations and Future work.}
\textcolor{black}{Strong overall trends and low average selection regret do not ensure equally reliable backbone selection on every target dataset. The generalization proxies in our main experiments are also limited to retrieval and OVSS. Future work should improve selection reliability across targets, evaluate other proxies and broader VLM families, and clarify when and how advances in pretrained models improve anomaly detection and localization. These insights could guide ZSAD methods that reliably benefit from advances in foundation models.}

\section*{LLM Usage Statement}
We used OpenAI Codex to assist with developing code for experiments, data analysis, and the generation of tables and figures, as well as refining the wording and grammar of the \mainedit{main paper and supplementary material} and identifying relevant literature.
No generative AI tools were used to formulate the research question or originate the central research idea.
All AI-assisted content, including text, references, code, tables, figures, and reported numerical results, was reviewed and verified by the authors, who take full responsibility for the final content, claims, and artifacts.

{
    \small
    \bibliographystyle{ieeenat_fullname}
    \bibliography{references}
}
\clearpage
\setcounter{page}{1}
\renewcommand{\thepage}{S\arabic{page}}
\setcounter{table}{0}
\setcounter{figure}{0}
\setcounter{equation}{0}
\renewcommand{\theHtable}{supp.\arabic{table}}
\renewcommand{\theHfigure}{supp.\arabic{figure}}
\renewcommand{\theHequation}{supp.\arabic{equation}}
\vfuzz=0.1pt
\captionsetup[table]{position=top,skip=4pt}
\setlength{\suppcolumnwidth}{\columnwidth}
\frenchspacing
\setlength{\dblfloatsep}{6pt plus 2pt minus 2pt}
\maketitlesupplementary
\hypertarget{supplementary-start}{}
\appendix

\section{Preliminaries}

\paragraph{Text prototypes for ZSAD.}
For an object category $c$, let $\mathcal{P}_N^c$ and $\mathcal{P}_A^c$
denote sets of normal and anomalous descriptions, respectively. For example,
they may contain ``a photo of a normal bottle'' and ``a photo of a damaged
bottle.'' The frozen text encoder $f_T$ first embeds each prompt, after which
the embeddings within each state are averaged to form a prototype:
\begin{align}
    e(p) &= \operatorname{normalize}(f_T(p)),\\
    t_N^c &= \operatorname{normalize}\!\left(
    \frac{1}{|\mathcal{P}_N^c|}
    \sum_{p\in\mathcal{P}_N^c} e(p)\right),\\
    t_A^c &= \operatorname{normalize}\!\left(
    \frac{1}{|\mathcal{P}_A^c|}
    \sum_{p\in\mathcal{P}_A^c} e(p)\right).
    \label{eq:text-prototype}
\end{align}
Here, $\operatorname{normalize}(u)=u/\lVert u\rVert_2$. The pair
$(t_N^c,t_A^c)$ defines the fixed class-specific normal--anomaly prototypes
used for training-free scoring. In the main paper, superscript $q$ denotes
learned global or local prototypes, while $\mathrm{ref}$ denotes the fixed
generic prototypes that define the reference text axis.

\paragraph{CLIP ViT forwarding and anomaly scoring.}
The CLIP~\textcolor{black}{\cite{radford2021learning}} visual encoder divides an image into $N_p$ patches and prepends a CLS
token, producing
\begin{equation}
    \suppedit{H^0=\operatorname{LN}_{\mathrm{pre}}\!\left([h_{\mathrm{cls}}^0;h_1^0;\ldots;h_{N_p}^0]+E_{\mathrm{pos}}\right).}
\end{equation}
\suppedit{Here, $\operatorname{LN}_{\mathrm{pre}}$ is the frozen layer normalization applied before the first transformer block.}
Each transformer block receives $H^{l-1}$ and constructs its query, key, and
value representations from layer-normalized tokens:
\begin{align}
    U^l &= \operatorname{LN}_{l,1}(H^{l-1}),\\
    (Q^l,K^l,V^l)
    &=\operatorname{Proj}_{q,k,v}^{l}(U^l),\\
    O^l &= \operatorname{Proj}_{o}^{l}\!\left[
    \operatorname{softmax}\!\left(
    \frac{Q^l(K^l)^\top}{\sqrt{d_h}}\right)V^l\right].
\end{align}
Here, $O^l$ denotes the self-attention output, with head concatenation omitted
for clarity. The block then adds the residual input and applies the FFN:
\begin{align}
    H_{\mathrm{sum}}^l &= H^{l-1}+O^l,\\
    H^l &= H_{\mathrm{sum}}^l+
    \operatorname{FFN}_l\!\left(
    \operatorname{LN}_{l,2}(H_{\mathrm{sum}}^l)\right).
    \label{eq:clip-visual-forward}
\end{align}
For the final block, the SFR formulation below uses
$X_{\mathrm{penul}}=H^{L-1}$, $X_{\mathrm{attn}}=O^L$,
$X_{\mathrm{sum}}=H_{\mathrm{sum}}^L$, and $X_{\mathrm{out}}=H^L$.
After the final block, the frozen post-normalization and visual projection
$W_v$ place the CLS and patch tokens of image $x_i$ in the shared image--text
space:
\begin{equation}
    \begin{aligned}
    \phi(h)&=\operatorname{normalize}\!\left(
    \operatorname{LN}_{\mathrm{post}}(h)W_v\right),\\
    Z_i&=[\phi(h_{i,\mathrm{cls}}^L);
    \phi(h_{i,1}^L);\ldots;\phi(h_{i,N_p}^L)]\\
    Z_i&=[z_{i,\mathrm{cls}};z_{i,1};\ldots;z_{i,N_p}].
    \end{aligned}
    \label{eq:clip-visual-features}
\end{equation}
Here, $i$ indexes the input image and the second index of $z_{i,u}$ indexes
its spatial patch. The normalization in $\phi$ is applied to each projected
token feature.
For any normalized visual feature $z$, its anomaly probability is obtained by
contrasting it with the two text prototypes:
\begin{equation}
    \mathcal A(z;t_N,t_A)=
    \frac{\exp(z^\top t_A/\tau)}
    {\exp(z^\top t_N/\tau)+\exp(z^\top t_A/\tau)}.
    \label{eq:binary-anomaly-score}
\end{equation}
Following the main-paper notation,
$\mathcal A^q(z)=\mathcal A(z;t_N^q,t_A^q)$ for branch
$q\in\{\mathrm{global},\mathrm{local}\}$.
The CLS feature gives the image-level score, whereas the patch features form
the pixel-level anomaly map:
\begin{equation}
    \begin{aligned}
        s_i^I &= \mathcal A(z_{i,\mathrm{cls}};t_N^c,t_A^c),\\
        s_{i,u}^P &= \mathcal A(z_{i,u};t_N^c,t_A^c),\\
        S_i^P &= \operatorname{Upsample}\!\left(
        \operatorname{Reshape}(\{s_{i,u}^P\}_{u=1}^{N_p})\right).
    \end{aligned}
    \label{eq:zsad-scores}
\end{equation}

\section{Detailed Formulation of Spatial Feature Recovery}
\label{sec:supp-sfr}

Let
$X_{\mathrm{penul}}=[X_{\mathrm{penul}}^{\mathrm{CLS}};
X_{\mathrm{penul}}^{\mathrm{P}}]$ denote the penultimate visual features
entering the final transformer block, where
$X_{\mathrm{penul}}^{\mathrm{CLS}}$ is the global class token and
$X_{\mathrm{penul}}^{\mathrm{P}}=[x_1;\ldots;x_{N_p}]$ contains the $N_p$
local patch tokens. The query, key, and value representations are
\begin{equation}
    (Q,K,V)=\operatorname{Proj}_{q,k,v}\!\left(
    \operatorname{LN}(X_{\mathrm{penul}})\right).
    \label{eq:supp-sfr-qkv}
\end{equation}
We partition each representation into its CLS and patch rows, for example,
$Q=[Q^{\mathrm{CLS}};Q^{\mathrm{P}}]$, and analogously define $K$ and $V$.
To apply self--self attention only to the patch tokens, SFR retains the CLS
query but replaces the patch queries with their key
representations~\textcolor{black}{\cite{sclip}}:
\begin{equation}
    \widetilde{Q}=[Q^{\mathrm{CLS}};K^{\mathrm{P}}],\qquad
    A^{\mathrm{SFR}}=\operatorname{softmax}\!\left(
    \frac{\widetilde{Q}K^\top}{\sqrt{d_h}}\right).
    \label{eq:supp-sfr-query}
\end{equation}
Here, $A^{\mathrm{SFR}}$ is the resulting attention map. Its CLS row follows
standard Q--K attention, whereas its patch rows follow K--K attention. The
final block produces
\begin{equation}
    \begin{aligned}
        X_{\mathrm{attn}}
        &=\operatorname{Proj}_{o}(A^{\mathrm{SFR}}V),\\
        X_{\mathrm{sum}}
        &=X_{\mathrm{penul}}+X_{\mathrm{attn}},\\
        X_{\mathrm{out}}
        &=X_{\mathrm{sum}}+
        \operatorname{FFN}\!\left(\operatorname{LN}(X_{\mathrm{sum}})\right).
    \end{aligned}
    \label{eq:supp-sfr-features}
\end{equation}
SFR uses $X_{\mathrm{out}}^{\mathrm{CLS}}$ for \textcolor{black}{anomaly detection} and the
attention-only output $X_{\mathrm{attn}}^{\mathrm{P}}$ for \textcolor{black}{anomaly localization}.
The latter bypasses the final residual connection and FFN before being
projected into the shared image--text space~\textcolor{black}{\cite{clearclip}}.

\section{Implementation and Reproducibility Details}
\label{sec:supp-implementation}

\paragraph{Cross-dataset protocol.}
We use MVTec-AD~\textcolor{black}{\cite{bergmann2019mvtec}} as the auxiliary source when evaluating
VisA~\textcolor{black}{\cite{zou2022spot}}, and VisA as the source when evaluating MVTec-AD,
BTAD~\textcolor{black}{\cite{mishra2021vtadl}}, DTD-Synthetic~\textcolor{black}{\cite{aota2023zeroshot}},
DAGM~\textcolor{black}{\cite{wieler2007weakly}}, and
Real-IAD~\cite{wang2024realiad}. \suppedit{UFA is fitted using normal images
from the auxiliary source's training split, whereas prompt learning uses
images, image labels, and anomaly masks from the source's test split.
The target test split is used only for evaluation.}

\paragraph{Visual feature construction.}
All methods use an input resolution of 518 and no Gaussian smoothing. \supprevision{\suppedit{For the nine backbones used in the main experiments,} anomaly detection uses global/CLS
scores and localization uses patch scores. WinCLIP retains native multi-scale
window aggregation. SFR uses attention-only K--K features; UFA aligns all
intermediate Q--K attention outputs to the final SFR patch space.
Section~\ref{sec:supp-v2-expansion-inventory} describes expanded-set paths,
including CoCa's native global pooling and residual-/FFN-retaining local features.} \textcolor{black}{For each backbone,
we use 20 normal images per source class and sample 256 spatial indices per
image. At each sampled index, we pair the intermediate feature with the final
SFR feature from the same image and location. We concatenate these pairs
across source classes and fit one Procrustes
mapping~\cite{schonemann1966generalized} for each intermediate layer.}

\paragraph{\textcolor{black}{Backbone checkpoints.}}
\textcolor{black}{\supprevision{\suppedit{For the nine backbones used in the main experiments,} we use
the OpenCLIP~\cite{cherti2023scaling} architectures}
\texttt{ViT-B-32} (B/32), \texttt{ViT-B-16} (B/16), and \texttt{ViT-L-14}
(L/14). The OpenAI (OAI) and LAION-400M (L400M) checkpoint identifiers are
\texttt{openai} and \texttt{laion400m\_e32}. The respective LAION-2B (L2B)
identifiers are \texttt{laion2b\_s34b\_b79k},
\texttt{laion2b\_s34b\_b88k}, and \texttt{laion2b\_s32b\_b82k}.}

\paragraph{Prompt optimization.}
The image- and pixel-level prompts each contain 12 learnable context tokens.
\suppedit{The context tokens are initialized from $\mathcal{N}(0,0.02^2)$.}
We optimize them for 15 epochs with AdamW~\textcolor{black}{\cite{loshchilov2019decoupled}},
\suppedit{with $\beta=(0.5,0.999)$, a constant learning rate of
$1\mathrm{e}{-4}$, and weight decay $1\mathrm{e}{-4}$.
The training seed and base seed for prompt initialization are 122.
UFA sampling uses seed 0.} \textcolor{black}{The
image- and pixel-level objectives follow the
AnomalyCLIP~\cite{anomalyclip} loss protocol with
$\lambda_{\mathrm{global}}=1$ and $\lambda_{\mathrm{local}}=4$. \suppedit{We set the
Text-Axis Margin Loss weight to $\lambda_M=0.25$ and its margin to $m=0.85$
uniformly across all target datasets and backbones.}}
Cached visual features are
sharded with batch size 2, matching the number and order of optimizer updates
used for the reported results.
\suppedit{Sensitivity analyses for $\lambda_M$ and $m$ are provided in
Tables~\ref{tab:anchor-loss} and~\ref{tab:anchor-margin}, respectively.}

\paragraph{\textcolor{black}{Scoring and reference prototypes.}}
\suppedit{For TrendAD, we fix the binary-scoring temperature to $\tau=0.07$.
The reference normal and anomalous prototypes use the WinCLIP prompt ensemble
with the generic category name ``object.'' Pixel-level anomaly maps are
bilinearly upsampled to the evaluation resolution with
\texttt{align\_corners=False}.}

\begingroup
\begin{table*}[!t]\centering\small
\captionsetup{font=small}
\renewcommand{\arraystretch}{0.90}
\setlength{\tabcolsep}{2.4pt}
\caption{Additional image-level AP and pixel-level AUPRO (\%) on six benchmarks. Each dataset cell averages nine backbones after category macro-averaging. Mean weights the six datasets equally; Trend ($\rho$) correlates the corresponding retrieval or OVSS proxy with six-target mean AP or AUPRO across backbones. Best and second-best results are bold and underlined using unrounded values.}
\label{tab:supp-main-extra-metrics}
\begin{tabular*}{\textwidth}{@{\extracolsep{\fill}}cccccccccc}\toprule
\raisebox{6.3pt}{\textbf{Task}} & \raisebox{6.3pt}{\textbf{Datasets}} & \shortstack[c]{\strut\textbf{CLIP}\\[-0.35ex]{\footnotesize\strut ICML 2021}} & \shortstack[c]{\strut\textbf{WinCLIP}\\[-0.35ex]{\footnotesize\strut CVPR 2023}} & \shortstack[c]{\strut\textbf{AnomalyCLIP}\\[-0.35ex]{\footnotesize\strut ICLR 2024}} & \shortstack[c]{\strut\textbf{AA-CLIP}\\[-0.35ex]{\footnotesize\strut CVPR 2025}} & \shortstack[c]{\strut\textbf{FAPrompt}\\[-0.35ex]{\footnotesize\strut ICCV 2025}} & \shortstack[c]{\strut\textbf{MRAD-CLIP}\\[-0.35ex]{\footnotesize\strut ICLR 2026}} & \shortstack[c]{\strut\textbf{AdaptCLIP}\\[-0.35ex]{\footnotesize\strut AAAI 2026}} & \shortstack[c]{\strut\textbf{TrendAD}\\[-0.35ex]{\footnotesize\strut Ours}} \\

\midrule
\multirow{8}{*}{\shortstack{Image-level\\AP}} & MVTec-AD & 91.91 & \underline{91.94} & 91.03 & 85.66 & 91.17 & 90.18 & 90.02 & \textbf{92.64} \\
 & VisA & 76.13 & \underline{76.14} & 73.15 & 75.52 & 75.50 & 72.50 & 74.87 & \textbf{77.59} \\
 & BTAD & 83.15 & 83.30 & \textbf{86.85} & 80.03 & 85.92 & 77.32 & 83.54 & \underline{86.72} \\
 & DTD-Syn. & 92.87 & \underline{92.89} & 89.90 & 85.21 & 89.38 & 91.00 & 88.63 & \textbf{92.97} \\
 & DAGM & 77.76 & \underline{77.80} & 70.06 & 56.25 & 66.00 & 72.99 & 63.78 & \textbf{80.08} \\
 & Real-IAD & 59.40 & \underline{59.41} & 58.86 & 56.93 & 58.73 & 56.53 & 58.84 & \textbf{61.51} \\
\cmidrule(lr){2-10}
 & Mean & 80.20 & \underline{80.25} & 78.31 & 73.27 & 77.78 & 76.75 & 76.61 & \textbf{81.92} \\
 & Trend ($\rho$) $\uparrow$ & 0.67 & \underline{0.73} & -0.55 & -0.28 & 0.25 & -0.22 & -0.63 & \textbf{0.95} \\
\midrule
\multirow{8}{*}{\shortstack{Pixel-level\\AUPRO}} & MVTec-AD & 4.28 & 36.73 & 66.51 & 72.33 & \underline{74.05} & 60.43 & \textbf{76.03} & 73.97 \\
 & VisA & 8.32 & 42.57 & 73.67 & \underline{79.00} & 78.86 & 78.15 & 76.34 & \textbf{81.55} \\
 & BTAD & 7.62 & 32.30 & 52.24 & 61.95 & \textbf{64.96} & 48.50 & \underline{63.15} & 63.06 \\
 & DTD-Syn. & 3.22 & 32.58 & 62.84 & 68.84 & 72.85 & 53.35 & \underline{73.32} & \textbf{73.50} \\
 & DAGM & 4.02 & 57.96 & 48.48 & 61.45 & \underline{67.23} & 53.61 & \textbf{69.64} & 66.30 \\
 & Real-IAD & 3.95 & 31.66 & 61.44 & \textbf{74.58} & 70.95 & 55.51 & \underline{73.95} & 72.48 \\
\cmidrule(lr){2-10}
 & Mean & 5.23 & 38.97 & 60.86 & 69.69 & 71.48 & 58.26 & \textbf{72.07} & \underline{71.81} \\
 & Trend ($\rho$) $\uparrow$ & 0.43 & -0.25 & \underline{0.75} & -0.13 & 0.45 & 0.67 & 0.68 & \textbf{0.83} \\
\bottomrule
\end{tabular*}
\end{table*}
\endgroup

\begin{table*}[!t]
\begin{minipage}[t]{\suppcolumnwidth}\vspace{0pt}
\captionsetup{type=table}
\centering
\small
\setlength{\tabcolsep}{4.0pt}
\renewcommand{\arraystretch}{1.05}
\caption{Learnable parameters (M) of ZSAD methods trained on auxiliary
datasets. Counts
\suppedit{include unique parameters in optimizer groups (both stages for MRAD-CLIP);
frozen CLIP parameters and closed-form UFA mappings are excluded.}}
\label{tab:supp-learnable-parameters}
\begin{tabular}{lccc}
\toprule
\multirow{2}{*}{\textbf{Method}} &
\multicolumn{3}{c}{\textbf{Learnable Parameters (M)}} \\
\cmidrule(lr){2-4}
& \makebox[0.16\columnwidth][c]{\textbf{B/32}} & \makebox[0.16\columnwidth][c]{\suppedit{\textbf{B/16}}} & \makebox[0.16\columnwidth][c]{\textbf{L/14}} \\
\midrule
AnomalyCLIP & 3.706 & 3.706 & 5.555  \\
AA-CLIP     & 6.554 & 6.554 & 12.583 \\
FAPrompt & 5.509 & 5.509 & 9.612 \\
MRAD-CLIP & 7.644 & 7.644 & 14.214 \\
AdaptCLIP   & 1.099 & 1.099 & 1.763  \\
\textbf{TrendAD} & \textbf{0.025} & \textbf{0.025} & \textbf{0.037} \\
\bottomrule
\end{tabular}

\end{minipage}\hfill%
\begin{minipage}[t]{\suppcolumnwidth}\vspace{0pt}
\captionsetup{type=table}
\centering
\centering
\small
\setlength{\tabcolsep}{3.0pt}
\renewcommand{\arraystretch}{0.90}
\caption{Pretrained proxy scores [rank] and mean retrieval/OVSS rank for
backbone selection.}
\label{tab:supp-proxy-backbone-ranking}
\begin{tabular}{lccc}
\toprule
\multirow{2}{*}[-0.25em]{\textbf{CLIP Variant}} &
\textbf{Image proxy} &
\textbf{Pixel proxy} &
\textbf{Joint} \\
\cmidrule(lr){2-2}\cmidrule(lr){3-3}\cmidrule(lr){4-4}
& \shortstack{\textbf{Retrieval R@5}\\\textbf{[Rank]}} &
\shortstack{\textbf{OVSS mIoU}\\\textbf{[Rank]}} &
\shortstack{\textbf{Mean}\\\textbf{rank}} \\
\midrule
L/14--L2B & \textbf{86.67 [1]} & 34.64 [8] & 4.5 \\
L/14--L400M & 84.72 [2] & 35.65 [7] & 4.5 \\
B/16--L2B & 84.47 [3] & \textbf{41.52 [1]} & \textbf{2.0} \\
B/32--L2B & 82.45 [4] & 36.56 [5] & 4.5 \\
B/16--L400M & 82.07 [5] & 39.36 [3] & 4.0 \\
L/14--OAI & 81.26 [6] & 37.98 [4] & 5.0 \\
B/16--OAI & 79.35 [7] & 40.84 [2] & 4.5 \\
B/32--L400M & 78.64 [8] & 32.93 [9] & 8.5 \\
B/32--OAI & 77.33 [9] & 35.73 [6] & 7.5 \\
\bottomrule
\end{tabular}

\end{minipage}
\end{table*}

\paragraph{Experimental environment.}
Our experiments ran on Ubuntu 22.04 with two AMD EPYC 7763 64-core CPUs,
1 TiB of host memory, and NVIDIA A100 PCIe 80GB GPUs. Each model
process used one GPU unless stated otherwise. The software environment used
Python 3.10.12, PyTorch 2.5.1 with CUDA 12.1, torchvision 0.20.1,
OpenCLIP 3.3.0, NumPy 1.26.4, and scikit-learn 1.7.2.

\paragraph{Trend measurement.}
\supprevision{Trainable baselines use official implementations, retrained
on \suppedit{the nine backbones used in the main experiments}. Global generalization averages
bidirectional Recall@5 on Flickr30K and COCO~\cite{young2014flickr30k,lin2014coco}.
Local generalization averages mIoU on VOC20, Cityscapes, ADE20K, and Pascal
Context~\cite{everingham2010pascal,cordts2016cityscapes,zhou2017ade20k,mottaghi2014pascalcontext}
using parameter-free ClearCLIP, with expanded-set paths in
Sec.~\ref{sec:supp-v2-expansion-inventory}.
Retrieval uses 224-pixel inputs. OVSS uses aspect-preserving resize
$(2048,448)$, stride 224, and crop size 448 (224 on Cityscapes).
Generalization--AD Trend is Spearman's $\rho$ between proxy and AD AUROC
across backbones, or pretraining checkpoints (Sec.~\ref{sec:supp-checkpoint-trajectory}). \suppedit{Baseline comparisons and the backbone and checkpoint analyses equally
weight six class-macro-averaged targets.}
AP/AUPRO uses nine backbones and six targets. Ablation studies use the same
backbones and five targets, excluding Real-IAD.}

\paragraph{\textcolor{black}{Cohen's $d$ effect-size analysis.}}
\textcolor{black}{For normal and anomalous scores with means $\mu_N$ and
$\mu_A$, standard deviations $s_N$ and $s_A$, and sample sizes $n_N$ and
$n_A$, we compute the scalar Cohen's effect
size~\cite{cohen1988statistical} $d_{\mathrm{Cohen}}$ as}
\begin{equation}
    \color{black}
    \begin{aligned}
        d_{\mathrm{Cohen}}&=\frac{\mu_A-\mu_N}{s_{\mathrm{pooled}}},\\
        s_{\mathrm{pooled}}&=
        \sqrt{\frac{(n_N-1)s_N^2+(n_A-1)s_A^2}{n_N+n_A-2}}.
    \end{aligned}
    \label{eq:supp-cohens-d}
\end{equation}
\textcolor{black}{This scalar is distinct from the text-axis vectors
$d_q$ and $d_{\mathrm{ref}}$ in the main paper. A positive
$d_{\mathrm{Cohen}}$ indicates that anomaly scores are higher than normal
scores along the evaluated text axis. The I/P $d$ headings in the result
tables abbreviate image-/pixel-level $d_{\mathrm{Cohen}}$.}

\section{Extended Benchmark and Backbone Selection}

\subsection{Additional Evaluation Metrics}
\suppedit{Table~\ref{tab:supp-main-extra-metrics} reports image AP and pixel AUPRO.}
AP evaluates ranking under class imbalance, while AUPRO measures
region-level localization. TrendAD achieves the highest mean AP (81.9) and
AP correlation (0.95), ranking first in AP on five targets and second on
BTAD. Its mean AUPRO (71.8) is second to AdaptCLIP (72.1), while its AUPRO
correlation is higher (0.83 versus 0.68). TrendAD therefore maintains closer
agreement with the pretrained OVSS ranking at a comparable mean AUPRO.

\begin{table*}[!t]
\begin{minipage}{\textwidth}
\captionsetup{type=table}\centering
\captionsetup{type=table}

\centering\small
\color{black}
\captionsetup{font={small,color=black}}
\setlength{\tabcolsep}{4pt}
\renewcommand{\arraystretch}{0.94}
\caption{Method-wise proxy-guided backbone selection from all nine candidates.
The same mean retrieval/OVSS rank selects ViT-B/16--LAION-2B for every method,
target, and task. Selected is this backbone's mean AUROC (\%); Oracle averages
the best AUROC chosen separately for each method, target, and task. Regret is
the mean target-wise Oracle minus Selected, in AUROC percentage points.
All means weight the six targets equally. Bold marks the highest Selected
AUROC and lowest Regret per task, using unrounded values.}
\label{tab:supp-proxy-selection-regret}
\begin{tabular*}{\textwidth}{@{\extracolsep{\fill}}lrrrrrr@{}}
\toprule
& \multicolumn{3}{c}{\textbf{Anomaly detection}} &
\multicolumn{3}{c}{\textbf{Anomaly localization}} \\
\cmidrule(lr){2-4}\cmidrule(lr){5-7}
\textbf{Method} & Selected & Oracle & Regret $\downarrow$ &
Selected & Oracle & Regret $\downarrow$ \\
\midrule
CLIP & 83.02 & 84.51 & 1.49 & 25.92 & 39.64 & 13.72 \\
WinCLIP & 83.08 & 84.57 & 1.48 & 73.00 & 82.89 & 9.90 \\
AnomalyCLIP & 74.87 & 83.27 & 8.40 & 88.69 & 90.79 & 2.10 \\
AA-CLIP & 72.64 & 80.63 & 7.99 & 72.30 & 92.81 & 20.50 \\
FAPrompt & 78.60 & 82.84 & 4.24 & 90.24 & 92.89 & 2.65 \\
MRAD-CLIP & 76.67 & 81.86 & 5.19 & \textbf{93.40} & 94.90 & 1.50 \\
AdaptCLIP & 75.01 & 82.35 & 7.34 & 90.50 & 93.42 & 2.92 \\
\midrule
TrendAD & \textbf{84.30} & 85.25 & \textbf{0.95} & 90.50 & 91.88 & \textbf{1.38} \\
\bottomrule
\end{tabular*}

\end{minipage}
\par\vspace{6pt}
\begin{minipage}{\textwidth}
\captionsetup{type=table}\centering

\par

\centering\small
\color{black}
\captionsetup{font={small,color=black}}
\setlength{\tabcolsep}{3pt}
\renewcommand{\arraystretch}{0.94}
\caption{Dataset-wise regret of the same proxy-selected backbone,
ViT-B/16--LAION-2B, for all eight methods. Each cell is the best AUROC among
the nine candidates minus the selected backbone's AUROC for the same method,
target, and task, in AUROC percentage points. Lower is better. Bold marks the
lowest displayed regret in each column, separately for each task. Means
weight all six targets equally and are computed before rounding.}
\label{tab:supp-proxy-selection-target-regret}
\begin{tabular*}{\textwidth}{@{\extracolsep{\fill}}lrrrrrrr@{}}
\toprule
\textbf{Method} & \textbf{MVTec-AD} & \textbf{VisA} & \textbf{BTAD} &
\textbf{DTD-Syn.} & \textbf{DAGM} & \textbf{Real-IAD} & \textbf{Mean} \\
\midrule
\multicolumn{8}{c}{\textit{Anomaly detection regret $\downarrow$ (AUROC percentage points)}} \\
\midrule
CLIP & 1.32 & 5.78 & 1.75 & \textbf{0.00} & \textbf{0.00} & 0.10 & 1.49 \\
WinCLIP & 1.40 & 5.70 & 1.70 & \textbf{0.00} & \textbf{0.00} & 0.09 & 1.48 \\
AnomalyCLIP & 6.40 & 9.90 & 11.90 & 8.90 & 10.50 & 2.81 & 8.40 \\
AA-CLIP & \textbf{0.00} & 5.20 & 21.24 & 16.55 & 4.92 & \textbf{0.00} & 7.99 \\
FAPrompt & 6.21 & 4.30 & 4.30 & 2.50 & 3.79 & 4.33 & 4.24 \\
MRAD-CLIP & 5.05 & 15.29 & 6.24 & \textbf{0.00} & 0.29 & 4.26 & 5.19 \\
AdaptCLIP & 8.40 & 8.40 & 5.70 & 12.40 & 7.20 & 1.97 & 7.34 \\
TrendAD & \textbf{0.00} & \textbf{1.69} & \textbf{1.00} & 0.90 & 0.90 & 1.23 & \textbf{0.95} \\
\midrule
\multicolumn{8}{c}{\textit{Anomaly localization regret $\downarrow$ (AUROC percentage points)}} \\
\midrule
CLIP & 10.98 & 15.99 & 18.33 & 17.11 & \textbf{1.20} & 18.71 & 13.72 \\
WinCLIP & 4.30 & 15.10 & 5.00 & 13.70 & 8.80 & 12.47 & 9.90 \\
AnomalyCLIP & \textbf{0.40} & 4.70 & \textbf{0.00} & \textbf{0.00} & 7.50 & \textbf{0.00} & 2.10 \\
AA-CLIP & 25.49 & 0.24 & 28.04 & 24.90 & 24.91 & 19.45 & 20.50 \\
FAPrompt & 3.79 & 1.67 & 5.76 & 2.00 & 2.67 & \textbf{0.00} & 2.65 \\
MRAD-CLIP & 0.76 & 3.77 & 0.48 & 2.42 & 1.59 & \textbf{0.00} & 1.50 \\
AdaptCLIP & 2.80 & 1.20 & 2.30 & 4.90 & 6.30 & \textbf{0.00} & 2.92 \\
TrendAD & 0.96 & \textbf{0.10} & 2.09 & \textbf{0.00} & 5.12 & \textbf{0.00} & \textbf{1.38} \\
\bottomrule
\end{tabular*}

\par

\end{minipage}
\end{table*}

\subsection{Learnable-Parameter Comparison}
\begingroup
\spaceskip=0.9\fontdimen2\font plus \fontdimen3\font minus \fontdimen4=-1
\suppedit{Table~\ref{tab:supp-learnable-parameters} compares learnable parameter
counts for B/32, B/16, and L/14.}
TrendAD learns only 12-token normal and anomalous contexts for its global and
local branches with text width $d_T$: $4 \times 12 \times d_T$ parameters, or 0.0246M for B/32 and
B/16 and 0.0369M for L/14. The larger L/14 count reflects its wider text
embeddings, without additional trainable modules. SFR is parameter-free and
UFA is fitted in closed form. TrendAD uses 44.7--47.8$\times$ fewer learnable parameters than
AdaptCLIP, the smallest auxiliary-training baseline.
\par\endgroup

\subsection{Proxy-Guided Backbone Selection}

\begingroup
\color{black}
\suppedit{Table~\ref{tab:supp-proxy-backbone-ranking} compares retrieval and OVSS
rankings. L/14--L2B ranks first and eighth, respectively, while B/16--L2B
ranks third and first. We average the two proxy ranks to select one AD
backbone for both detection and localization. The lowest mean rank selects
B/16--L2B as the shared backbone for every method and target.}

Table~\ref{tab:supp-proxy-selection-regret} compares the selected AUROC with
the oracle, obtained by choosing the best of the nine backbones for each
method, target, and task. TrendAD achieves the lowest six-target mean regret
for anomaly detection (0.95) and localization (1.38 AUROC percentage points).

Table~\ref{tab:supp-proxy-selection-target-regret} details the variation in
regret across individual targets. TrendAD's detection regret remains within
0.00--1.69 percentage points on all six targets, whereas AnomalyCLIP and
AdaptCLIP reach 11.90 and 12.40 points, respectively, and AA-CLIP reaches
21.24 points on BTAD. Localization regret also varies substantially for
several baselines: AA-CLIP ranges from 0.24 on VisA to 28.04 on BTAD.
These losses show that proxy-guided selection can miss substantially better
AD backbones.
TrendAD has the lowest mean regret for both tasks, although its localization
regret reaches 5.12 points on DAGM.
\par
\endgroup

\begin{table*}[!t]
\begin{minipage}{\textwidth}
\captionsetup{type=table}\centering
\captionsetup{type=table}
\centering\footnotesize
\setlength{\tabcolsep}{1pt}
\caption{Backbone-wise \textcolor{black}{anomaly detection} on six equally weighted targets. Cells report mean AUROC $[\text{generalization rank}\!\to\!\text{AD rank}]$; rank 1 is strongest. Ranks use full-precision values and average ranks for ties. Proxy ranks are defined in Table~\ref{tab:supp-proxy-backbone-ranking}.}
\label{tab:supp-cross-method-backbone-image}
\begin{tabular*}{\textwidth}{@{\extracolsep{\fill}}lcccccccc@{}}\toprule
\textbf{CLIP Variant} & CLIP & WinCLIP & AnomalyCLIP & AA-CLIP & FAPrompt & MRAD-CLIP & AdaptCLIP & TrendAD \\
\midrule
L/14--L2B & 82.0 $[1\!\to\!2]$ & 82.0 $[1\!\to\!2]$ & 69.0 $[1\!\to\!9]$ & 70.9 $[1\!\to\!6]$ & 73.9 $[1\!\to\!8]$ & 71.6 $[1\!\to\!9]$ & 64.9 $[1\!\to\!9]$ & 84.5 $[1\!\to\!1]$ \\
L/14--L400M & 79.3 $[2\!\to\!5]$ & 79.4 $[2\!\to\!5]$ & 79.0 $[2\!\to\!2]$ & 66.4 $[2\!\to\!8]$ & 78.7 $[2\!\to\!3]$ & 77.3 $[2\!\to\!2]$ & 77.1 $[2\!\to\!4]$ & 81.6 $[2\!\to\!4]$ \\
B/16--L2B & 83.0 $[3\!\to\!1]$ & 83.1 $[3\!\to\!1]$ & 74.9 $[3\!\to\!8]$ & 72.6 $[3\!\to\!3]$ & 78.6 $[3\!\to\!4]$ & 76.7 $[3\!\to\!4]$ & 75.0 $[3\!\to\!7]$ & 84.3 $[3\!\to\!2]$ \\
B/32--L2B & 80.2 $[4\!\to\!4]$ & 80.3 $[4\!\to\!4]$ & 75.0 $[4\!\to\!7]$ & 64.2 $[4\!\to\!9]$ & 77.4 $[4\!\to\!7]$ & 73.9 $[4\!\to\!8]$ & 73.8 $[4\!\to\!8]$ & 81.6 $[4\!\to\!5]$ \\
B/16--L400M & 81.5 $[5\!\to\!3]$ & 81.6 $[5\!\to\!3]$ & 78.9 $[5\!\to\!3]$ & 72.0 $[5\!\to\!5]$ & 80.2 $[5\!\to\!1]$ & 77.2 $[5\!\to\!3]$ & 77.5 $[5\!\to\!2]$ & 80.8 $[5\!\to\!6]$ \\
L/14--OAI & 78.7 $[6\!\to\!6]$ & 78.6 $[6\!\to\!6]$ & 79.1 $[6\!\to\!1]$ & 76.9 $[6\!\to\!1]$ & 79.1 $[6\!\to\!2]$ & 76.1 $[6\!\to\!6]$ & 78.0 $[6\!\to\!1]$ & 81.7 $[6\!\to\!3]$ \\
B/16--OAI & 73.4 $[7\!\to\!9]$ & 73.6 $[7\!\to\!9]$ & 78.0 $[7\!\to\!5]$ & 72.6 $[7\!\to\!4]$ & 69.5 $[7\!\to\!9]$ & 77.8 $[7\!\to\!1]$ & 77.0 $[7\!\to\!6]$ & 79.5 $[7\!\to\!7]$ \\
B/32--L400M & 77.2 $[8\!\to\!8]$ & 77.3 $[8\!\to\!8]$ & 78.4 $[8\!\to\!4]$ & 67.0 $[8\!\to\!7]$ & 77.6 $[8\!\to\!6]$ & 74.5 $[8\!\to\!7]$ & 77.1 $[8\!\to\!5]$ & 76.8 $[8\!\to\!9]$ \\
B/32--OAI & 77.4 $[9\!\to\!7]$ & 77.4 $[9\!\to\!7]$ & 77.7 $[9\!\to\!6]$ & 73.6 $[9\!\to\!2]$ & 78.0 $[9\!\to\!5]$ & 76.2 $[9\!\to\!5]$ & 77.1 $[9\!\to\!3]$ & 78.8 $[9\!\to\!8]$ \\
\midrule
Spearman $\rho$ & \underline{0.78} & \underline{0.78} & -0.30 & -0.42 & 0.03 & -0.15 & -0.50 & \textbf{0.85} \\
\bottomrule\end{tabular*}

\end{minipage}
\end{table*}
\begin{table*}[!t]
\begin{minipage}{\textwidth}
\captionsetup{type=table}\centering
\footnotesize\setlength{\tabcolsep}{1pt}

\caption{Backbone-wise \textcolor{black}{anomaly localization} on six equally weighted targets. Cells report mean AUROC $[\text{generalization rank}\!\to\!\text{AD rank}]$; rank 1 is strongest. Ranks use full-precision values and average ranks for ties. Proxy ranks are defined in Table~\ref{tab:supp-proxy-backbone-ranking}.}
\label{tab:supp-cross-method-backbone-pixel}
\begin{tabular*}{\textwidth}{@{\extracolsep{\fill}}lcccccccc@{}}\toprule
\textbf{CLIP Variant} & CLIP & WinCLIP & AnomalyCLIP & AA-CLIP & FAPrompt & MRAD-CLIP & AdaptCLIP & TrendAD \\
\midrule
B/16--L2B & 25.9 $[1\!\to\!5]$ & 73.0 $[1\!\to\!4]$ & 88.7 $[1\!\to\!1]$ & 72.3 $[1\!\to\!9]$ & 90.2 $[1\!\to\!3]$ & 93.4 $[1\!\to\!3]$ & 90.5 $[1\!\to\!2]$ & 90.5 $[1\!\to\!2]$ \\
B/16--OAI & 34.0 $[2\!\to\!3]$ & 60.3 $[2\!\to\!7]$ & 86.0 $[2\!\to\!4]$ & 89.2 $[2\!\to\!4]$ & 86.5 $[2\!\to\!8]$ & 92.2 $[2\!\to\!4]$ & 90.5 $[2\!\to\!3]$ & 91.1 $[2\!\to\!1]$ \\
B/16--L400M & 34.9 $[3\!\to\!1]$ & 68.9 $[3\!\to\!5]$ & 87.7 $[3\!\to\!2]$ & 87.2 $[3\!\to\!6]$ & 91.8 $[3\!\to\!1]$ & 93.6 $[3\!\to\!2]$ & 89.9 $[3\!\to\!4]$ & 90.2 $[3\!\to\!3]$ \\
L/14--OAI & 27.6 $[4\!\to\!4]$ & 60.0 $[4\!\to\!8]$ & 86.5 $[4\!\to\!3]$ & 92.5 $[4\!\to\!1]$ & 91.7 $[4\!\to\!2]$ & 94.8 $[4\!\to\!1]$ & 93.4 $[4\!\to\!1]$ & 89.1 $[4\!\to\!4]$ \\
B/32--L2B & 21.7 $[5\!\to\!9]$ & 78.9 $[5\!\to\!3]$ & 78.6 $[5\!\to\!6]$ & 85.7 $[5\!\to\!7]$ & 86.9 $[5\!\to\!6]$ & 56.9 $[5\!\to\!9]$ & 86.6 $[5\!\to\!8]$ & 88.8 $[5\!\to\!5]$ \\
B/32--OAI & 34.9 $[6\!\to\!2]$ & 79.8 $[6\!\to\!2]$ & 77.5 $[6\!\to\!7]$ & 87.3 $[6\!\to\!5]$ & 86.7 $[6\!\to\!7]$ & 57.6 $[6\!\to\!8]$ & 87.6 $[6\!\to\!7]$ & 86.5 $[6\!\to\!8]$ \\
L/14--L400M & 22.9 $[7\!\to\!8]$ & 51.6 $[7\!\to\!9]$ & 76.8 $[7\!\to\!8]$ & 90.9 $[7\!\to\!2]$ & 87.5 $[7\!\to\!5]$ & 70.1 $[7\!\to\!6]$ & 88.1 $[7\!\to\!6]$ & 87.7 $[7\!\to\!6]$ \\
L/14--L2B & 25.2 $[8\!\to\!6]$ & 62.4 $[8\!\to\!6]$ & 66.2 $[8\!\to\!9]$ & 89.8 $[8\!\to\!3]$ & 84.9 $[8\!\to\!9]$ & 90.1 $[8\!\to\!5]$ & 83.5 $[8\!\to\!9]$ & 86.8 $[8\!\to\!7]$ \\
B/32--L400M & 24.2 $[9\!\to\!7]$ & 82.0 $[9\!\to\!1]$ & 83.6 $[9\!\to\!5]$ & 84.6 $[9\!\to\!8]$ & 88.8 $[9\!\to\!4]$ & 61.2 $[9\!\to\!7]$ & 89.2 $[9\!\to\!5]$ & 85.6 $[9\!\to\!9]$ \\
\midrule
Spearman $\rho$ & 0.48 & -0.22 & \underline{0.78} & -0.18 & 0.33 & 0.57 & 0.67 & \textbf{0.93} \\
\bottomrule\end{tabular*}

\end{minipage}
\end{table*}

\subsection{Comparison with Existing Methods}
\suppedit{Tables~\ref{tab:supp-cross-method-backbone-image} and
\ref{tab:supp-cross-method-backbone-pixel} show the generalization and AD ranks
of each backbone, with AD ranks based on six-target mean AUROC.}
The candidate backbones and proxy rankings are shared across methods.
With TrendAD, the highest retrieval-ranked backbone remains strongest for
anomaly detection, while the two highest OVSS-ranked backbones rank first
and second for anomaly localization.
The lowest-ranked proxy models also remain near the bottom. In contrast,
WinCLIP moves B/32--L400M from ninth in OVSS to first in localization,
whereas AnomalyCLIP moves L/14--L2B from first in retrieval to ninth in
detection. These inversions contrast with \mbox{TrendAD's} agreement across both
stronger and weaker proxy-ranked backbones.

\section{Expanded Backbones and Pretraining Checkpoints}
\label{sec:supp-v2-expanded-backbones}
\subsection{Backbone Inventory and Implementation}
\label{sec:supp-v2-expansion-inventory}

\suppedit{This section describes the 18 backbones in main-paper
Table~2.} \suppedit{The nine backbones used in the main experiments} form a $3\times3$ architecture--pretraining
grid. Each subsequent stage adds three backbones. All additional backbones
use the same experimental settings as the nine backbones used in the main
experiments.

\supprevision{Table~\ref{tab:supp-v2-expansion-checkpoints} lists checkpoint
identifiers and links to public weights. ViT-T/16 and ViT-S/16 are the CLIP baselines
released with CLIP-KD/SLIP.} 

\paragraph{Architecture-specific paths.}
All encoders remain frozen and use their native global outputs, tokenizers,
text encoders, and projections. CLIP, SLIP, and FG-CLIP retain attention-only
K--K SFR, intermediate Q--K UFA, and ClearCLIP-style Q--Q OVSS features.
SLIP uses its official causal text tower, and FG-CLIP uses its released
short-text branch. CoCa uses native contrastive attention-query pooling
globally and text-CLS pooling with its padding-mask convention. Its local
K--K features retain residual paths and the FFN, with native contrastive
query-0 pooling on each singleton patch token. UFA aligns intermediate Q--K
features to this local anchor using source-normal calibration. CoCa's OVSS
proxy uses this K--K extension.

\subsection{Backbone-Wise Performance and Trend}
\label{sec:supp-v2-expansion-results}

We evaluate whether the Generalization--AD Trends observed for the nine
backbones used in the main experiments persist across a broader set of
backbones. We progressively add models with different pretraining data,
smaller and larger model sizes, and different training objectives and
supervision. Table~\ref{tab:supp-v2-expansion-scores} reports retrieval R@5,
OVSS mIoU, and six-target mean image and pixel AUROC for each backbone,
together with the correlations at each expansion stage. TrendAD maintains
high global and local trends throughout the expansion, reaching 0.938 and
0.909 across all 18 backbones. The correlations remain high within the nine
additional backbones alone (0.917 and 0.983, respectively).

\subsection{Pretraining Checkpoint Analysis}
\label{sec:supp-checkpoint-trajectory}
\begingroup
\color{black}
Figure~\ref{fig:supp-checkpoint-trajectory} compares seven checkpoints from one
ViT-B/16--LAION-400M pretraining trajectory, using final prompt checkpoints
and the AD settings in Sec.~\ref{sec:supp-implementation}.
SFR reverses the local trend from $-0.643$ to 0.893. UFA and prompt learning
raise it to 0.964 and 1.000, respectively, while mean localization AUROC
improves from 28.01 to 88.50 over the full pipeline. Prompt learning also
improves the global trend from 0.929 to 0.964.
Table~\ref{tab:supp-checkpoint-targets} shows that SFR improves local
checkpoint-wise correlations on all six targets, turning five negative
correlations positive. UFA further improves four correlations and preserves the other two.

\par
\endgroup

\clearpage
\onecolumn
\noindent\begin{minipage}{\textwidth}
\captionsetup{type=table}\centering
\footnotesize\setlength{\tabcolsep}{1pt}

\par
\captionsetup{type=table}

\centering\footnotesize
\setlength{\tabcolsep}{3pt}
\renewcommand{\arraystretch}{0.90}
\setlength{\aboverulesep}{1pt}
\setlength{\belowrulesep}{1pt}
\caption{The exact 18 backbones in main-paper Table~2, grouped by the stage at which they enter the cumulative set. Checkpoint identifiers are the evaluation loader tags. The T/16 and S/16 entries are CLIP contrastive baselines. T/16 does not use distillation. DFN-2B uses 39 billion training samples seen, rather than 39 billion unique pairs. The FG-CLIP L/14 release has a native resolution of 336. All AD evaluations use 518-pixel inputs. The DFN-5B H/14 entry retains its native QuickGELU activation.}
\label{tab:supp-v2-expansion-checkpoints}
\begin{tabular*}{\textwidth}{@{\extracolsep{\fill}}llll@{}}
\toprule
Family & Architecture & Pretraining / release & Checkpoint identifier \\
\midrule
\multicolumn{4}{l}{\suppedit{\textit{Main experiments}}} \\
CLIP & ViT-B/32 & LAION-2B & \texttt{laion2b\_s34b\_b79k} \\
CLIP & ViT-B/32 & LAION-400M & \texttt{laion400m\_e32} \\
CLIP & ViT-B/32 & OpenAI & \texttt{openai} \\
CLIP & ViT-B/16 & LAION-2B & \texttt{laion2b\_s34b\_b88k} \\
CLIP & ViT-B/16 & LAION-400M & \texttt{laion400m\_e32} \\
CLIP & ViT-B/16 & OpenAI & \texttt{openai} \\
CLIP & ViT-L/14 & LAION-2B & \texttt{laion2b\_s32b\_b82k} \\
CLIP & ViT-L/14 & LAION-400M & \texttt{laion400m\_e32} \\
CLIP & ViT-L/14 & OpenAI & \texttt{openai} \\
\midrule
\multicolumn{4}{l}{\textit{+ Pretraining sources}} \\
CLIP & ViT-B/32 & \supprevision{\href{https://huggingface.co/laion/CLIP-ViT-B-32-DataComp.XL-s13B-b90K}{DataComp-XL}~\cite{gadre2023datacomp}} & \texttt{datacomp\_xl\_s13b\_b90k} \\
CLIP & ViT-B/16 & \supprevision{\href{https://dl.fbaipublicfiles.com/MMPT/metaclip/b16_fullcc2.5b.pt}{MetaCLIP-2.5B}~\cite{xu2024metaclip}} & \texttt{metaclip\_fullcc} \\
CLIP & ViT-L/14 & \supprevision{\href{https://huggingface.co/apple/DFN2B-CLIP-ViT-L-14-39B}{DFN-2B, 39B seen}~\cite{fang2024dfn}} & \texttt{dfn2b\_s39b} \\
\midrule
\multicolumn{4}{l}{\textit{+ Model sizes}} \\
CLIP & ViT-T/16 & \supprevision{\href{https://github.com/winycg/CLIP-KD/releases/download/CLIP-KDv0.1/ViT_T_16_cc3m_12m_ep32.pt}{CC3M+CC12M, 32 epochs}~\cite{yang2024clipkd}} & \texttt{clip\_cc3m12m\_e32} \\
CLIP & ViT-S/16 & \supprevision{\href{https://dl.fbaipublicfiles.com/slip/clip_small_25ep.pt}{YFCC15M, 25 epochs}~\cite{mu2022slip}} & \texttt{clip\_yfcc15m\_e25} \\
CLIP & ViT-H/14 & \supprevision{\href{https://huggingface.co/apple/DFN5B-CLIP-ViT-H-14}{DFN-5B}~\cite{fang2024dfn}} & \texttt{dfn5b} \\
\midrule
\multicolumn{4}{l}{\textit{+ VLM families}} \\
CoCa & ViT-B/32 & \supprevision{\href{https://huggingface.co/laion/CoCa-ViT-B-32-laion2B-s13B-b90k}{LAION-2B}~\cite{yu2022coca}} & \texttt{laion2b\_s13b\_b90k} \\
SLIP & ViT-B/16 & \supprevision{\href{https://dl.fbaipublicfiles.com/slip/slip_base_100ep.pt}{YFCC15M, 100 epochs}~\cite{mu2022slip}} & \texttt{slip\_yfcc15m\_e100} \\
FG-CLIP & ViT-L/14@336 & \supprevision{\href{https://huggingface.co/qihoo360/fg-clip-large}{FG-CLIP release}~\cite{xie2025fgclip}} & \texttt{fgclip} \\
\bottomrule\end{tabular*}

\par

\end{minipage}
\par\vspace{10pt}
\noindent\begin{minipage}{\textwidth}
\captionsetup{type=table}\centering
\captionsetup{type=table}

\centering\small
\setlength{\tabcolsep}{3pt}
\renewcommand{\arraystretch}{1.08}
\caption{Proxy scores, final TrendAD AUROC (\%), and cumulative trends for 18 backbones. R@5 averages bidirectional Flickr30K and COCO scores. mIoU averages four OVSS benchmarks. AD AUROC weights six class-macro-averaged targets equally. Correlations use full-precision mean AUROC and ranks recomputed within each listed set, with average ranks for ties. The last row uses only the nine additional backbones.}
\label{tab:supp-v2-expansion-scores}
\begin{tabular*}{\textwidth}{@{\extracolsep{\fill}}llrrrr@{}}
\toprule
Architecture & Checkpoint & R@5 & mIoU & I-AUROC & P-AUROC \\
\midrule
\multicolumn{6}{l}{\textit{Main experiments} ($N=9$, Global $\rho=0.850$, Local $\rho=0.933$)} \\
ViT-B/32 & LAION-2B & 82.45 & 36.56 & \suppedit{81.64} & \suppedit{88.79} \\
ViT-B/32 & LAION-400M & 78.64 & 32.93 & \suppedit{76.85} & \suppedit{85.58} \\
ViT-B/32 & OpenAI & 77.33 & 35.73 & \suppedit{78.80} & \suppedit{86.48} \\
ViT-B/16 & LAION-2B & 84.47 & 41.52 & \suppedit{84.30} & \suppedit{90.50} \\
ViT-B/16 & LAION-400M & 82.07 & 39.36 & \suppedit{80.84} & \suppedit{90.19} \\
ViT-B/16 & OpenAI & 79.35 & 40.84 & \suppedit{79.48} & \suppedit{91.07} \\
ViT-L/14 & LAION-2B & 86.67 & 34.64 & \suppedit{84.46} & \suppedit{86.75} \\
ViT-L/14 & LAION-400M & 84.72 & 35.65 & \suppedit{81.65} & \suppedit{87.73} \\
ViT-L/14 & OpenAI & 81.26 & 37.98 & \suppedit{81.74} & \suppedit{89.09} \\
\midrule
\multicolumn{6}{l}{\textit{+ Pretraining sources} (cumulative $N=12$, Global $\rho=0.888$, Local $\rho=0.881$)} \\
ViT-B/32 & DataComp-XL & 79.75 & 32.21 & \suppedit{80.17} & \suppedit{86.81} \\
ViT-B/16 & MetaCLIP-2.5B & 84.00 & 39.50 & \suppedit{85.04} & \suppedit{90.98} \\
ViT-L/14 & DFN-2B (39B seen) & 88.50 & 39.99 & \suppedit{86.72} & \suppedit{91.22} \\
\midrule
\multicolumn{6}{l}{\textit{+ Model sizes} (cumulative $N=15$, Global $\rho=0.943$, Local $\rho=0.889$)} \\
ViT-T/16 & CLIP, CC3M+CC12M & 61.79 & 8.22 & \suppedit{73.24} & \suppedit{80.65} \\
ViT-S/16 & CLIP, YFCC15M & 52.29 & 3.67 & \suppedit{69.50} & \suppedit{83.41} \\
ViT-H/14 & DFN-5B & 90.74 & 36.26 & \suppedit{86.95} & \suppedit{90.54} \\
\midrule
\multicolumn{6}{l}{\textit{+ VLM families} (cumulative $N=18$, Global $\rho=0.938$, Local $\rho=0.909$)} \\
ViT-B/32 & CoCa, LAION-2B & 80.41 & 17.95 & \suppedit{74.42} & \suppedit{83.80} \\
ViT-B/16 & SLIP, YFCC15M & 65.01 & 33.34 & \suppedit{69.58} & \suppedit{88.41} \\
ViT-L/14@336 & FG-CLIP & 87.83 & 41.30 & \suppedit{88.88} & \suppedit{93.32} \\
\midrule
\multicolumn{6}{l}{\textit{Additional nine only} ($N=9$, Global $\rho=0.917$, Local $\rho=0.983$)} \\
\bottomrule\end{tabular*}

\par

\end{minipage}
\par
\clearpage
\noindent\begin{minipage}{\textwidth}
\captionsetup{type=figure}\centering
\captionsetup{type=figure}

\centering
\includegraphics[width=\textwidth]{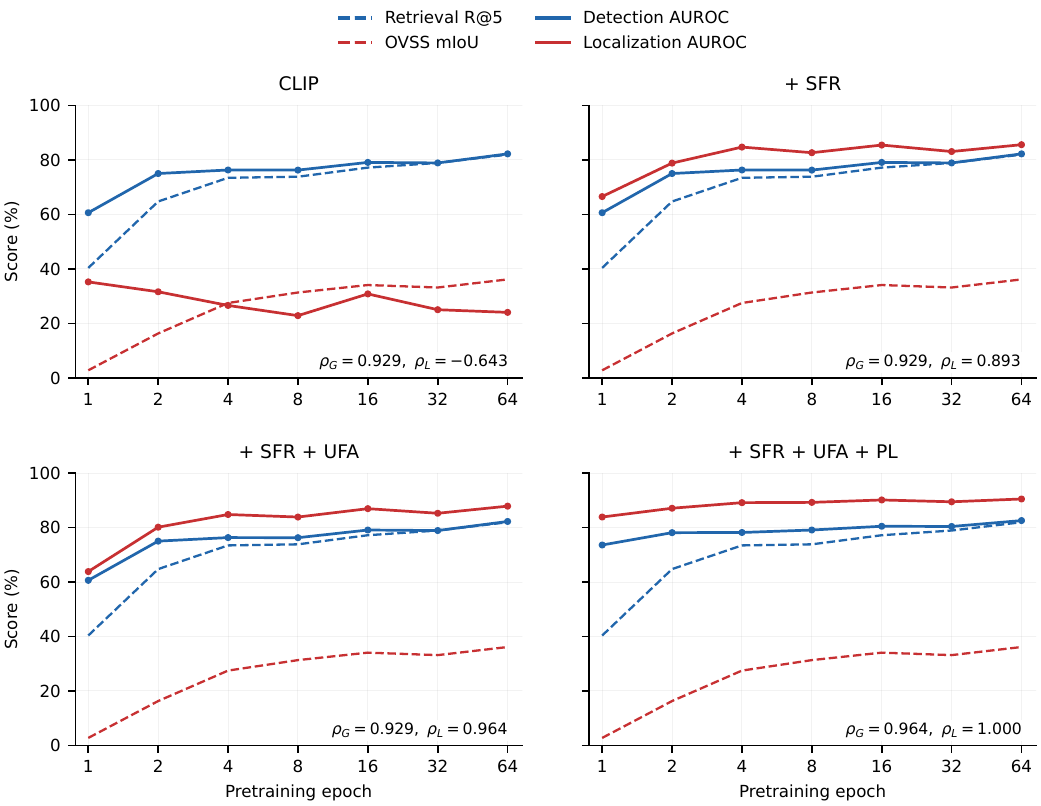}
\captionsetup{font={small,color=black}}
\caption{Trend preservation along one ViT-B/16--LAION-400M pretraining trajectory. Dashed curves show generalization proxies; solid curves show \suppedit{six-target} mean AD AUROC. Panels add SFR, UFA, and prompt learning cumulatively. The same seven checkpoints as in the main paper are spaced logarithmically.}
\label{fig:supp-checkpoint-trajectory}
\end{minipage}
\par\vspace{14pt}
\noindent\begin{minipage}{\textwidth}
\captionsetup{type=table}\centering

\par
\captionsetup{type=table}

\centering\normalsize
\setlength{\tabcolsep}{5pt}
\renewcommand{\arraystretch}{1.18}
\caption{Target-specific correlations over the same seven checkpoints. Global values are shared by CLIP, SFR, and UFA. The final row correlates \suppedit{six-target} mean AUROC with the proxy; it does not average target-specific correlations.}
\label{tab:supp-checkpoint-targets}
\begin{tabular*}{\textwidth}{@{\extracolsep{\fill}}lrrrrrr@{}}
\toprule
& \multicolumn{2}{c}{Global Trend ($\rho_G$)} & \multicolumn{4}{c}{Local Trend ($\rho_L$)} \\
\cmidrule(lr){2-3}\cmidrule(lr){4-7}
Target & CLIP/SFR/UFA & + PL & CLIP & + SFR & + UFA & + PL \\
\midrule
MVTec-AD & 1.000 & 1.000 & -0.250 & 0.643 & 0.964 & 0.107 \\
VisA & 0.357 & -0.036 & 0.214 & 0.500 & 0.750 & 0.750 \\
BTAD & 0.500 & 0.464 & -0.643 & 0.679 & 0.821 & 0.607 \\
DTD-Syn. & 0.929 & 0.821 & -0.643 & 0.607 & 0.607 & 0.607 \\
DAGM & 0.857 & 0.821 & -0.429 & 0.929 & 0.929 & 0.964 \\
\suppedit{Real-IAD} & \suppedit{0.750} & \suppedit{0.429} & \suppedit{-0.321} & \suppedit{0.607} & \suppedit{0.643} & \suppedit{0.857} \\
\midrule
\suppedit{Six-target mean} & \suppedit{0.929} & 0.964 & \suppedit{-0.643} & 0.893 & 0.964 & \suppedit{1.000} \\
\bottomrule\end{tabular*}

\par

\end{minipage}
\par
\clearpage
\noindent\begin{minipage}{\textwidth}
\captionsetup{type=table}\centering
\captionsetup{type=table}

\centering
\small
\setlength{\tabcolsep}{2.8pt}
\renewcommand{\arraystretch}{1.08}
\caption{Backbone-wise rank preservation across the cumulative TrendAD
stages on the five targets, excluding Real-IAD. Each cell reports AUROC
$[\text{generalization rank}\!\to\!\text{AD rank}]$, using retrieval rank for
\textcolor{black}{anomaly detection} and OVSS rank for \textcolor{black}{anomaly localization}. Rank 1 is strongest; the
final row reports the corresponding Spearman $\rho$. AD ranks and correlations
are computed from full-precision AUROC values before rounding.}
\label{tab:supp-stage-average}
\begin{tabular*}{\textwidth}{@{\extracolsep{\fill}}lcccccc}
\toprule
\multirow{2}{*}[-0.25em]{\textbf{CLIP Variant}} & \multicolumn{2}{c}{\textbf{\textcolor{black}{Anomaly detection}}} &
\multicolumn{4}{c}{\textbf{\textcolor{black}{Anomaly localization}}} \\
\cmidrule(lr){2-3}\cmidrule(lr){4-7}
& \textbf{CLIP} & \textbf{+PL} &
\textbf{CLIP} & \textbf{+SFR} & \textbf{+UFA} & \textbf{+PL} \\
\midrule
L/14--L2B & 85.2 $[1\!\to\!2]$ & 87.9 $[1\!\to\!1]$ & 28.2 $[8\!\to\!5]$ & 77.7 $[8\!\to\!8]$ & 81.8 $[8\!\to\!8]$ & 85.6 $[8\!\to\!8]$ \\
L/14--L400M & 82.0 $[2\!\to\!5]$ & 84.5 $[2\!\to\!3]$ & 25.2 $[7\!\to\!8]$ & 78.3 $[7\!\to\!7]$ & 81.6 $[7\!\to\!9]$ & 86.7 $[7\!\to\!6]$ \\
B/16--L2B & 86.5 $[3\!\to\!1]$ & 87.8 $[3\!\to\!2]$ & 27.5 $[1\!\to\!6]$ & 83.2 $[1\!\to\!2]$ & 86.8 $[1\!\to\!3]$ & 89.9 $[1\!\to\!2]$ \\
B/32--L2B & 83.4 $[4\!\to\!4]$ & 84.4 $[4\!\to\!5]$ & 22.7 $[5\!\to\!9]$ & 82.4 $[5\!\to\!5]$ & 86.4 $[5\!\to\!5]$ & 88.3 $[5\!\to\!5]$ \\
B/16--L400M & 85.1 $[5\!\to\!3]$ & 83.7 $[5\!\to\!6]$ & 36.3 $[3\!\to\!1]$ & 83.0 $[3\!\to\!3]$ & 86.5 $[3\!\to\!4]$ & 89.7 $[3\!\to\!3]$ \\
L/14--OAI & 81.4 $[6\!\to\!6]$ & 84.5 $[6\!\to\!4]$ & 29.9 $[4\!\to\!4]$ & 85.3 $[4\!\to\!1]$ & 88.6 $[4\!\to\!1]$ & 88.4 $[4\!\to\!4]$ \\
B/16--OAI & 75.8 $[7\!\to\!9]$ & 82.6 $[7\!\to\!7]$ & 34.6 $[2\!\to\!2]$ & 82.8 $[2\!\to\!4]$ & 86.9 $[2\!\to\!2]$ & 90.7 $[2\!\to\!1]$ \\
B/32--L400M & 80.4 $[8\!\to\!8]$ & 79.6 $[8\!\to\!9]$ & 25.4 $[9\!\to\!7]$ & 79.8 $[9\!\to\!6]$ & 84.4 $[9\!\to\!6]$ & 85.3 $[9\!\to\!9]$ \\
B/32--OAI & 80.5 $[9\!\to\!7]$ & 82.0 $[9\!\to\!8]$ & 34.5 $[6\!\to\!3]$ & 77.1 $[6\!\to\!9]$ & 82.0 $[6\!\to\!7]$ & 86.3 $[6\!\to\!7]$ \\
\midrule
\textbf{Spearman's $\rho$} & 0.78 & \textbf{0.92} & 0.43 & 0.73 & 0.77 & \textbf{0.97} \\
\bottomrule
\end{tabular*}
\captionsetup{skip=4pt}

\end{minipage}
\par\vspace{10pt}
\begin{multicols*}{2}
\raggedcolumns

\section{Component and Representation Analysis}
\label{sec:supp-spatial-feature-diagnostics}

\setlength{\dbltextfloatsep}{8pt plus 2pt minus 2pt}
\setlength{\textfloatsep}{12pt plus 2pt minus 2pt}
\subsection{Stage-Wise Rank Recovery}
Table~\ref{tab:supp-stage-average} traces how individual backbone ranks are
recovered across the cumulative stages. For \textcolor{black}{\mbox{anomaly localization}}, vanilla CLIP maps
the highest OVSS-ranked backbone to AD rank 6. SFR moves it to rank 2, and the
final model maps the three highest proxy ranks to AD ranks 2, 1, and 3.

At the image level, prompt learning similarly restores the top three retrieval
backbones to the top three AD positions.

The improvement in the aggregate trend therefore reflects a systematic correction of rank inversions across
the candidate set.

\subsection{SFR Attention Variants}
\label{sec:supp-sfr-attention-ablation}

Table~\ref{tab:supp-dense-attention-ablation} compares the self--self attention
variants used to construct the final patch features. Replacing standard
Q--K attention with any self--self variant substantially improves P-AUROC,
but their effects on backbone ordering differ. V--V achieves the highest
P-AUROC of 82.7 but a local trend of only 0.12, whereas K--K retains 81.1
P-AUROC and achieves the strongest local trend of 0.73.

\par\vspace{10pt}
\noindent\begin{minipage}{\linewidth}
\captionsetup{type=table}
\begingroup

\centering
\small
{\small
\setlength{\tabcolsep}{8pt}
\renewcommand{\arraystretch}{1.15}
\caption{SFR pixel-attention ablation over five datasets and nine backbones. Only pixel attention is varied; the image-level path retains standard Q--K attention. Local Trend ($\rho$) is Spearman's rank correlation between OVSS and mean localization AUROC across backbones.}
\label{tab:supp-dense-attention-ablation}
\begin{tabular*}{\linewidth}{@{\extracolsep{\fill}}ccc@{}}
\toprule
\textbf{Pixel Attention} & \textbf{P-AUROC} & \textbf{Local Trend ($\rho$)} $\uparrow$ \\
\midrule
Q--K & 72.3 & -0.03 \\
Q--Q & 79.0 & 0.55 \\
K--K & 81.1 & \best{0.73} \\
V--V & \best{82.7} & 0.12 \\
\bottomrule
\end{tabular*}
}

\endgroup
\end{minipage}
\par
\columnbreak
\noindent\begin{minipage}[t]{\linewidth}
\captionsetup{type=table}
\centering
\small
\renewcommand{\arraystretch}{1.08}
\setlength{\tabcolsep}{1.0pt}
\caption{Backbone-wise geometry preservation of UFA-QK with P256/C20. \suppedit{Each row averages all intermediate layers and both auxiliary-source fits for one backbone.} Affinity metrics compare patch--patch similarity before and after alignment, and kNN overlap measures local-neighborhood preservation. \textcolor[rgb]{0,0,0}{Cosine sim. denotes the mean cosine similarity between paired intermediate and final SFR patch features, reported before and after alignment.}}
\label{tab:supp-ufa-geometry-backbone}
\begin{tabular*}{\linewidth}{@{\extracolsep{\fill}}lcccc@{}}
\toprule
\multirow{2}{*}{\textbf{CLIP Variant}} & \textbf{Aff.} & \textbf{Aff.} & \textbf{kNN} & \textcolor[rgb]{0,0,0}{\textbf{Cosine sim.}} \\
& $\rho$ $\uparrow$ & \textbf{L1} $\downarrow$ & \textbf{overlap} $\uparrow$ & \textbf{(pre, post)} \\
\midrule
B/32--OAI & 0.90 & 0.16 & 0.89 & (0.18, 0.96) \\
B/32--L400M & 0.94 & 0.08 & 0.91 & (0.08, 0.91) \\
B/32--L2B & 0.92 & 0.11 & 0.90 & (0.08, 0.95) \\
B/16--OAI & 0.92 & 0.11 & 0.88 & (0.08, 0.91) \\
B/16--L400M & 0.95 & 0.11 & 0.91 & (0.04, 0.87) \\
B/16--L2B & 0.92 & 0.15 & 0.89 & (0.06, 0.85) \\
L/14--OAI & 0.91 & 0.20 & 0.88 & (0.00, 0.90) \\
L/14--L400M & 0.90 & 0.11 & 0.91 & (0.03, 0.86) \\
L/14--L2B & 0.92 & 0.22 & 0.91 & (0.06, 0.80) \\
\bottomrule
\end{tabular*}

\par\vspace{8.3pt}
\begingroup
\ifdefined\previewexperimenttables
\renewcommand{\thetable}{7}
\fi
\centering
\small
\renewcommand{\arraystretch}{1.08}
\setlength{\tabcolsep}{1.0pt}
\caption{Calibration-image and patch-sampling ablation for UFA-QK. Each
Local Trend cell reports cross-backbone Spearman $\rho$ as (P-AUROC, P-AUPRO).}
\label{tab:ufa-patch-calibration}
\begin{tabular*}{\linewidth}{@{\extracolsep{\fill}}ccccc@{}}
\toprule
\textbf{Calib. images} & \textbf{Patches} & \multirow{2}{*}{\textbf{P-AUROC}} & \multirow{2}{*}{\textbf{P-AUPRO}} & \multirow{2}{*}{\shortstack{\textbf{Local Trend}\\\textbf{($\rho$)} $\uparrow$}} \\
\textbf{/class} & \textbf{/image} & & & \\
\midrule
1 & 128 & 84.8 & 67.2 & (0.67, 0.72) \\
1 & 256 & 84.9 & 67.4 & (0.63, 0.77) \\
5 & 128 & 84.7 & 67.2 & (0.58, 0.70) \\
5 & 256 & \best{85.0} & 67.6 & (0.67, 0.72) \\
10 & 128 & 84.8 & 67.3 & (0.73, 0.75) \\
10 & 256 & 84.7 & 67.2 & (0.75, \best{0.78}) \\
20 & 128 & 84.9 & 67.4 & (0.73, 0.77) \\
20 & 256 & \best{85.0} & \best{67.7} & (\best{0.77}, 0.77) \\
\bottomrule
\end{tabular*}

\endgroup

\end{minipage}
\par

\end{multicols*}
\clearpage
\begin{multicols*}{2}
\raggedcolumns
\subsection{UFA Geometry and Calibration}
Table~\ref{tab:supp-ufa-geometry-backbone} tests whether the closed-form
alignment behaves consistently across architectures and pretraining sources.
Affinity correlation remains between 0.90 and 0.95 and kNN overlap between
0.88 and 0.91, while \textcolor[rgb]{0,0,0}{the mean cosine similarity between paired
intermediate and final SFR patch features rises from 0.00--0.18 before alignment
to 0.80--0.96 afterward.} Across the evaluated calibration budgets (Table~\ref{tab:ufa-patch-calibration}),
P-AUROC varies by only 0.3 points and P-AUPRO by 0.5 points.
\textcolor{black}{\supprevision{UFA-QK and UFA-KK align intermediate
attention-only patch outputs computed with standard Q--K and self--self K--K
attention, respectively. UFA-FF aligns full intermediate block outputs,
including residual connections and the FFN. All three variants align to the
same final SFR patch space before fusion.} P256/C20 denotes 256 sampled patches per image
and 20 normal calibration images per class. We use this largest evaluated
calibration budget uniformly across all datasets and backbones.}

\subsection{Backbone-Wise Feature Geometry}
Table~\ref{tab:covariance-modelwise} verifies that the average pattern in
the main paper holds for every backbone. All nine CLIP variants begin with a
negative pixel-level Cohen's $d$. SFR makes it positive while reducing both
normal and anomalous \suppedit{mean variances} for every variant; UFA further reduces both
\suppedit{mean variances} and increases pixel separation in all nine cases. Prompt learning
leaves \suppedit{both UFA mean variances} exactly unchanged but increases pixel-level
Cohen's $d$ for every backbone. These consistent per-backbone changes support
the intended separation between visual feature construction and text-axis
optimization.
\par\medskip
\noindent\begin{minipage}{\linewidth}
\captionsetup{type=figure}
\captionsetup{position=bottom,skip=4pt}
\centering
\includegraphics[scale=0.965]{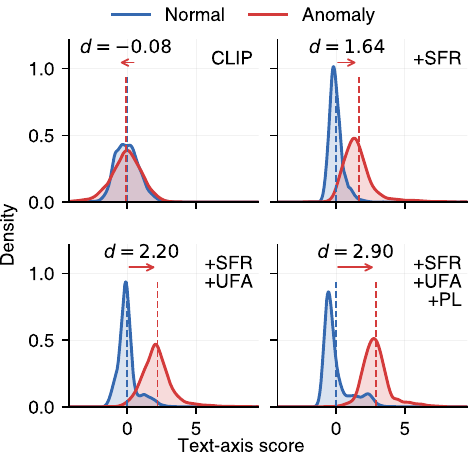}
    \caption{Patch-score distributions along the normal-to-anomaly text axis. Scores are standardized by the normal mean and pooled standard deviation. Dashed lines mark means, and arrows show Cohen's $d$.}
    \label{fig:supp-stagewise-density}
\end{minipage}
\par
\columnbreak
\noindent\begin{minipage}{\linewidth}
\captionsetup{type=table}
\centering\small
\caption{Per-backbone visual geometry, text-axis separation, and AD
performance. \suppedit{N/AN Var. denotes mean coordinate variance,
$\operatorname{tr}(\operatorname{Cov}(z))/D$, for normal/anomalous projected
patch features $z\in\mathbb{R}^D$, scaled by $10^4$}; I/P denote
image-/pixel-level Cohen's $d$ and AUROC. UFA is UFA-QK
P256/C20; PL changes only the learned text axes.}
\label{tab:covariance-modelwise}
\setlength{\tabcolsep}{0.7pt}
\renewcommand{\arraystretch}{1.02}
\begin{tabular*}{\linewidth}{@{\extracolsep{\fill}}llcccccc@{}}
\toprule
\multirow{2}{*}[-0.25em]{\shortstack[l]{\textbf{CLIP}\\\textbf{Variant}}} & \multirow{2}{*}[-0.25em]{\textbf{Setting}} & \multicolumn{2}{c}{\textbf{\suppedit{Var.}}} & \multicolumn{2}{c}{\textbf{Cohen's $d$}} & \multicolumn{2}{c}{\textbf{AUROC}} \\
\cmidrule(lr){3-4}\cmidrule(lr){5-6}\cmidrule(lr){7-8}
 & & \textbf{N} & \textbf{AN} & \textbf{I} & \textbf{P} & \textbf{I} & \textbf{P} \\
\midrule
\multirow{4}{*}{\shortstack[l]{B/32\\OAI}} & CLIP & 4.04 & 5.17 & 1.46 & -0.32 & 80.5 & 34.5 \\
 & +SFR & 1.05 & 1.28 & 1.46 & 0.81 & 80.5 & 77.1 \\
 & +UFA & 0.52 & 0.59 & 1.46 & 1.02 & 80.5 & 82.0 \\
 & +PL & 0.52 & 0.59 & 1.51 & 1.18 & 82.0 & 86.3 \\
\midrule
\multirow{4}{*}{\shortstack[l]{B/32\\L400M}} & CLIP & 8.30 & 9.53 & 1.43 & -0.55 & 80.4 & 25.4 \\
 & +SFR & 1.99 & 2.32 & 1.43 & 0.78 & 80.4 & 79.8 \\
 & +UFA & 1.08 & 1.15 & 1.43 & 0.99 & 80.4 & 84.4 \\
 & +PL & 1.08 & 1.15 & 1.35 & 1.09 & 79.6 & 85.3 \\
\midrule
\multirow{4}{*}{\shortstack[l]{B/32\\L2B}} & CLIP & 5.38 & 6.43 & 1.61 & -0.69 & 83.4 & 22.7 \\
 & +SFR & 2.00 & 2.73 & 1.61 & 0.90 & 83.4 & 82.4 \\
 & +UFA & 1.07 & 1.35 & 1.61 & 1.09 & 83.4 & 86.4 \\
 & +PL & 1.07 & 1.35 & 1.67 & 1.20 & 84.4 & 88.3 \\
\midrule
\multirow{4}{*}{\shortstack[l]{B/16\\OAI}} & CLIP & 5.77 & 6.50 & 1.42 & -0.39 & 75.8 & 34.6 \\
 & +SFR & 1.16 & 1.19 & 1.42 & 0.97 & 75.8 & 82.8 \\
 & +UFA & 0.59 & 0.57 & 1.42 & 1.21 & 75.8 & 86.9 \\
 & +PL & 0.59 & 0.57 & 1.89 & 1.48 & 82.6 & 90.7 \\
\midrule
\multirow{4}{*}{\shortstack[l]{B/16\\L400M}} & CLIP & \suppedit{9.13} & 9.91 & 1.66 & -0.30 & 85.1 & 36.3 \\
 & +SFR & 2.88 & 3.39 & 1.66 & 1.07 & 85.1 & 83.0 \\
 & +UFA & 1.65 & 1.83 & 1.66 & 1.24 & 85.1 & 86.5 \\
 & +PL & 1.65 & 1.83 & 1.56 & 1.39 & 83.7 & 89.7 \\
\midrule
\multirow{4}{*}{\shortstack[l]{B/16\\L2B}} & CLIP & 11.21 & \suppedit{11.17} & 1.71 & -0.60 & 86.5 & 27.5 \\
 & +SFR & 3.99 & 4.33 & 1.71 & 1.04 & 86.5 & 83.2 \\
 & +UFA & 2.31 & \suppedit{2.36} & 1.71 & 1.23 & 86.5 & 86.8 \\
 & +PL & 2.31 & \suppedit{2.36} & 1.88 & 1.39 & 87.8 & 89.9 \\
\midrule
\multirow{4}{*}{\shortstack[l]{L/14\\OAI}} & CLIP & 5.09 & 5.54 & 1.53 & -0.56 & 81.4 & 29.9 \\
 & +SFR & 1.22 & 1.34 & 1.53 & 1.05 & 81.4 & 85.3 \\
 & +UFA & 0.48 & 0.49 & 1.53 & 1.23 & 81.4 & 88.6 \\
 & +PL & 0.48 & 0.49 & 1.67 & 1.32 & 84.5 & 88.4 \\
\midrule
\multirow{4}{*}{\shortstack[l]{L/14\\L400M}} & CLIP & 9.03 & 8.42 & 1.55 & \suppedit{-0.72} & 82.0 & 25.2 \\
 & +SFR & 2.08 & \suppedit{2.05} & 1.55 & 0.84 & 82.0 & 78.3 \\
 & +UFA & 0.94 & 0.88 & 1.55 & 0.99 & 82.0 & 81.6 \\
 & +PL & 0.94 & 0.88 & 1.66 & 1.25 & 84.5 & 86.7 \\
\midrule
\multirow{4}{*}{\shortstack[l]{L/14\\L2B}} & CLIP & 6.87 & 7.20 & 1.71 & -0.63 & 85.2 & 28.2 \\
 & +SFR & 3.73 & 2.92 & 1.71 & 0.85 & 85.2 & 77.7 \\
 & +UFA & \suppedit{1.76} & 1.35 & 1.71 & 1.01 & 85.2 & 81.8 \\
 & +PL & \suppedit{1.76} & 1.35 & 2.01 & 1.24 & 87.9 & 85.6 \\
\bottomrule
\end{tabular*}

\end{minipage}
\par\medskip
\subsection{Stage-Wise Patch-Score Separation}
\label{sec:supp-patch-score-separation}

\suppedit{Figure~\ref{fig:supp-stagewise-density} shows stage-wise patch-score
separation for VisA \texttt{pipe\_\allowbreak fryum} with ViT-B/16 OpenAI.
SFR and UFA improve normal--anomalous separation. Prompt learning further
separates the scores through text-axis optimization with fused patch features fixed.}
\par
\end{multicols*}
\clearpage
\begin{multicols*}{2}
\raggedcolumns
\noindent\begin{minipage}{\linewidth}
\captionsetup{type=table}
\begingroup \ifdefined\previewexperimenttables \renewcommand{\thetable}{5} \fi
\centering
\small
\renewcommand{\arraystretch}{0.95}
\setlength{\tabcolsep}{0.8pt}
\caption{Text-Axis Margin Loss weight ablation at $m=0.85$.
We use sample-mean image CE and pixel Focal and Dice losses, with other
settings as in Sec.~C. Parentheses report global/local Spearman's $\rho$.}
\label{tab:anchor-loss}
\begin{tabular*}{\columnwidth}{@{\extracolsep{\fill}}ccccc@{}}
\toprule
\multirow{2}{*}[-0.25em]{\textbf{$\lambda_M$}} & \multicolumn{2}{c}{\textbf{Image-level}} & \multicolumn{2}{c}{\textbf{Pixel-level}} \\
\cmidrule(lr){2-3}\cmidrule(lr){4-5}
& \textbf{AUROC ($\rho$)} & \textbf{AP ($\rho$)} & \textbf{AUROC ($\rho$)} & \textbf{AUPRO ($\rho$)} \\
\midrule
0.00 & 81.8 (0.57) & 83.6 (0.53) & 87.8 (0.95) & 71.5 (0.77) \\
0.25 & \best{84.1} (\best{0.92}) & \best{86.0} (\best{0.90}) & \best{87.9} (\best{0.97}) & \best{71.7} (0.83) \\
0.50 & \best{84.1} (0.78) & 85.9 (0.77) & 87.8 (\best{0.97}) & 71.5 (0.83) \\
0.75 & \best{84.1} (0.78) & 85.8 (0.63) & 87.8 (\best{0.97}) & 71.5 (0.83) \\
1.00 & \best{84.1} (0.82) & 85.9 (0.63) & 87.8 (\best{0.97}) & 71.4 (\best{0.85}) \\
\bottomrule
\end{tabular*}

\endgroup

\end{minipage}
\par\vspace{4.5pt}
\noindent\begin{minipage}{\linewidth}
\captionsetup{type=table}
\begingroup \ifdefined\previewexperimenttables \renewcommand{\thetable}{6} \fi
\centering
\small
\renewcommand{\arraystretch}{0.95}
\setlength{\tabcolsep}{0.8pt}
\caption{Text-axis cosine-margin ablation with $\lambda_M=0.25$. All other
settings follow Table~\ref{tab:anchor-loss}. Parenthesized values report the
corresponding global or local trend (Spearman's $\rho$).}
\label{tab:anchor-margin}
\begin{tabular*}{\columnwidth}{@{\extracolsep{\fill}}ccccc@{}}
\toprule
\multirow{2}{*}[-0.25em]{\textbf{$m$}} & \multicolumn{2}{c}{\textbf{Image-level}} & \multicolumn{2}{c}{\textbf{Pixel-level}} \\
\cmidrule(lr){2-3}\cmidrule(lr){4-5}
& \textbf{AUROC ($\rho$)} & \textbf{AP ($\rho$)} & \textbf{AUROC ($\rho$)} & \textbf{AUPRO ($\rho$)} \\
\midrule
0.70 & 84.1 (0.82) & 86.0 (0.78) & \best{88.1} (0.92) & \best{72.1} (\best{0.83}) \\
0.75 & \best{84.3} (0.77) & \best{86.3} (0.73) & 88.0 (0.92) & 72.0 (\best{0.83}) \\
0.80 & \best{84.3} (0.85) & 86.2 (0.82) & 88.0 (\best{0.97}) & 71.9 (\best{0.83}) \\
0.85 & 84.1 (\best{0.92}) & 86.0 (0.90) & 87.9 (\best{0.97}) & 71.7 (\best{0.83}) \\
0.90 & 84.1 (0.82) & 86.0 (\best{0.92}) & 87.8 (\best{0.97}) & 71.6 (\best{0.83}) \\
0.95 & 84.1 (0.78) & 86.0 (\best{0.92}) & 87.8 (\best{0.97}) & 71.6 (\best{0.83}) \\
\bottomrule
\end{tabular*}

\endgroup

\end{minipage}
\par
\section{Prompt-Learning Sensitivity}

We evaluate sensitivity to $\lambda_M$ and $m$ using the five targets
in Sec.~C and all nine main backbones.

\subsection{Text-Axis Margin Loss Weight}
Table~\ref{tab:anchor-loss} evaluates the weight $\lambda_M$ of Text-Axis
Margin Loss. Removing the margin constraint ($\lambda_M=0$) reduces image
AUROC from 84.1 to 81.8 and its global trend from 0.92 to 0.57 relative to
$\lambda_M=0.25$. For $\lambda_M=0.25$--$1.00$, mean image- and pixel-level
AUROC remain nearly unchanged, but the global trend ranges
from 0.78 to 0.92. In contrast, the local AUROC trend remains at 0.97
throughout this range. Thus, similar mean AD performance can be accompanied
by different cross-backbone rankings, particularly for image-level detection.
We use $\lambda_M=0.25$ uniformly across all datasets and backbones.

\par

\subsection{Cosine Margin}
Table~\ref{tab:anchor-margin} evaluates the cosine margin $m$ with
$\lambda_M=0.25$. Across $m=0.70$--$0.95$, mean image- and pixel-level AUROC
vary by only 0.2 and 0.3 percentage points, respectively. The global AUROC
trend ranges from 0.77 to 0.92, whereas the local trend remains between
0.92 and 0.97, showing greater stability under margin changes. The margins
yielding the highest mean AUROC do not necessarily yield the strongest
rank correlation. At the shared setting $m=0.85$, the global and local
AUROC trends are 0.92 and 0.97, respectively.
\par
\columnbreak
\section{Robustness Analyses}
We test the stability of the Generalization--AD Trend using six AD targets.
We examine backbone and family exclusion, target-specific differences and
their implications for backbone selection, and sensitivity to proxy
benchmarks, inference methods, and evaluation tasks.

\subsection{Backbone and Family Exclusion}
\suppedit{Table~\ref{tab:supp-leaveout-correlation} tests whether a single model or
family creates the correlation.} Ranks are recomputed after each exclusion,
testing whether proxy and AD ordering remain consistent within the reduced
candidate set. Omitting each backbone in turn gives
TrendAD mean correlations of 0.84 and 0.93, with worst cases of 0.79 and 0.90.
Removing an entire architecture or pretraining family yields
0.71--0.94 at the image level and 0.83--1.00 at the pixel level. In contrast,
several baseline correlations change sign or vary sharply across exclusions.
The trend is therefore supported across the model set rather than by one
influential family.

\subsection{Target-Specific Trends}
\label{sec:supp-selection-diagnostics}
Table~\ref{tab:supp-target-specific-trend} compares target-specific and
aggregate cross-backbone correlations. TrendAD achieves the highest
aggregate trends for both image-level detection (0.850) and pixel-level
localization (0.933), but this agreement is not uniformly strong across
individual targets.
\par\vspace{4pt}
Table~\ref{tab:supp-target-auroc-distribution} distinguishes disagreement in
backbone ordering from the practical cost of backbone selection. On VisA,
the pixel-level trend is 0.233, yet mean \mbox{AUROC} across the nine backbones
is 93.37, the second-highest among the compared methods. The backbones span
91.67--94.34 \mbox{AUROC}, a range of 2.67 percentage points, so the rank
disagreements occur among models with similarly high AD performance.
The joint proxy-guided rule in Sec.~D.3 selects a backbone with
94.24 \mbox{AUROC}, only 0.10 percentage points below the best. In this case,
weak rank agreement has little impact on the \mbox{AUROC} attained by
proxy-guided selection.
\par\vspace{4pt}
The backbone-wise results in Table~\ref{tab:supp-target-backbone-auroc}
reveal how these rank reversals arise. Backbones with lower OVSS performance
also achieve high pixel \mbox{AUROC} on VisA. For example, L/14--L2B ranks
eighth by OVSS but first by pixel \mbox{AUROC}. Because Spearman's $\rho$
depends on ranks rather than \mbox{AUROC} gaps, such reversals can weaken the
trend even when performance differences are small. A low trend therefore
does not necessarily imply a large loss in AD performance from backbone
selection.
\par\vspace{4pt}
On DAGM, however, a pixel-level trend of 0.617 is accompanied by a selection
regret of 5.12 percentage points. This case highlights that strong aggregate
trends do not guarantee small selection losses on every target.

\par
\end{multicols*}
\clearpage
\twocolumn
\begin{table*}[p]
\begin{minipage}[t][\textheight][t]{\textwidth}
\begin{minipage}{\textwidth}
\captionsetup{type=table}
\centering\footnotesize\setlength{\tabcolsep}{2pt}
\renewcommand{\arraystretch}{0.92}
\caption{Backbone-exclusion sensitivity on six equally weighted targets. Full uses nine candidates; individual omissions use eight; family omissions use six. Each omission recomputes Spearman correlation within the remaining candidates. Best and second-best values within each task and column are bold and underlined, including ties at the displayed precision. Mean, minimum, and maximum are ranked separately.}
\label{tab:supp-leaveout-correlation}
\begin{tabular*}{\textwidth}{@{\extracolsep{\fill}}lccllllll@{}}\toprule
& & \shortstack{One backbone\\omitted} & \multicolumn{3}{c}{Architecture omitted} & \multicolumn{3}{c}{Pretraining omitted} \\
\cmidrule(lr){4-6}\cmidrule(lr){7-9}
Method & Full & Mean [Min, Max] & B/32 & B/16 & L/14 & OAI & L400M & L2B \\
\midrule\multicolumn{9}{c}{Global Generalization--AD Trend} \\
\midrule
CLIP & \underline{0.78} & \underline{0.77} [\underline{0.69}, \underline{0.86}] & \textbf{0.71} & \textbf{0.89} & \underline{0.71} & \underline{0.49} & \underline{0.89} & \underline{0.71} \\
WinCLIP & \underline{0.78} & \underline{0.77} [\underline{0.69}, \underline{0.86}] & \textbf{0.71} & \textbf{0.89} & \underline{0.71} & \underline{0.49} & \underline{0.89} & \underline{0.71} \\
AnomalyCLIP & -0.30 & -0.30 [-0.57, 0.00] & -0.43 & -0.31 & -0.49 & -0.37 & -0.77 & \textbf{0.77} \\
AA-CLIP & -0.42 & -0.41 [-0.62, -0.24] & -0.66 & -0.37 & -0.26 & 0.03 & -0.49 & -0.43 \\
FAPrompt & 0.03 & 0.03 [-0.21, 0.33] & \underline{-0.03} & -0.37 & 0.20 & -0.31 & -0.03 & 0.60 \\
MRAD-CLIP & -0.15 & -0.15 [-0.33, 0.21] & -0.49 & -0.37 & 0.03 & -0.14 & -0.54 & 0.43 \\
AdaptCLIP & -0.50 & -0.49 [-0.62, -0.29] & -0.54 & -0.60 & -0.60 & -0.49 & -0.77 & 0.26 \\
\textbf{TrendAD} & \textbf{0.85} & \textbf{0.84} [\textbf{0.79}, \textbf{0.95}] & \textbf{0.71} & \underline{0.77} & \textbf{0.94} & \textbf{0.94} & \textbf{0.94} & \textbf{0.77} \\
\midrule\multicolumn{9}{c}{Local Generalization--AD Trend} \\
\midrule
CLIP & 0.48 & 0.47 [0.40, 0.62] & 0.54 & 0.14 & 0.20 & 0.43 & 0.14 & \underline{0.66} \\
WinCLIP & -0.22 & -0.21 [-0.48, 0.12] & 0.54 & -0.37 & -0.83 & -0.09 & -0.31 & -0.26 \\
AnomalyCLIP & \underline{0.78} & \underline{0.78} [\underline{0.69}, \underline{0.93}] & \underline{0.83} & 0.43 & \underline{0.77} & \underline{0.66} & \textbf{0.94} & \underline{0.66} \\
AA-CLIP & -0.18 & -0.18 [-0.50, 0.17] & -0.71 & \underline{0.49} & -0.03 & -0.31 & -0.37 & 0.26 \\
FAPrompt & 0.33 & 0.33 [0.17, 0.62] & 0.37 & 0.26 & 0.14 & 0.54 & 0.54 & -0.09 \\
MRAD-CLIP & 0.57 & 0.55 [0.50, 0.62] & 0.43 & 0.03 & 0.60 & 0.54 & 0.60 & 0.60 \\
AdaptCLIP & 0.67 & 0.66 [0.60, 0.76] & 0.66 & 0.20 & \underline{0.77} & 0.60 & 0.77 & 0.60 \\
\textbf{TrendAD} & \textbf{0.93} & \textbf{0.93} [\textbf{0.90}, \textbf{0.98}] & \textbf{0.94} & \textbf{0.83} & \textbf{0.94} & \textbf{1.00} & \underline{0.89} & \textbf{0.94} \\
\bottomrule\end{tabular*}

\end{minipage}
\par\vspace{4pt}
\begin{minipage}{\textwidth}
\captionsetup{type=table}
\begingroup\color{black}
\centering\small
\captionsetup{font={small,color=black},position=top,skip=4pt}
\setlength{\tabcolsep}{3pt}\renewcommand{\arraystretch}{0.90}
\caption{Cross-backbone trends ($n=9$). Mean AD correlates each proxy with mean AUROC over targets. Bold/underline mark highest/second-highest values at displayed precision. Ties use average ranks.}
\label{tab:supp-target-specific-trend}
\begin{tabular*}{\textwidth}{@{\extracolsep{\fill}}lrrrrrrr@{}}\toprule
\textbf{Method} & \textbf{Mean AD $\boldsymbol{\rho}$ (6)} & \textbf{MVTec-AD} & \textbf{VisA} & \textbf{BTAD} & \textbf{DTD-Syn.} & \textbf{DAGM} & \textbf{Real-IAD} \\
\midrule
\multicolumn{8}{c}{\textit{Global: retrieval R@5 versus image AUROC}} \\
\midrule
CLIP & \underline{0.783} & 0.717 & \underline{0.683} & \underline{0.333} & \underline{0.450} & \underline{0.267} & \textbf{0.917} \\
WinCLIP & \underline{0.783} & \underline{0.736} & \underline{0.683} & \underline{0.333} & \underline{0.450} & \underline{0.267} & \underline{0.883} \\
AnomalyCLIP & -0.300 & -0.378 & -0.117 & -0.300 & -0.276 & -0.833 & -0.500 \\
AA-CLIP & -0.417 & -0.133 & 0.117 & 0.083 & -0.667 & -0.367 & -0.317 \\
FAPrompt & 0.033 & 0.033 & 0.100 & -0.217 & -0.033 & 0.050 & 0.133 \\
MRAD-CLIP & -0.150 & 0.167 & -0.467 & -0.317 & -0.217 & -0.050 & -0.233 \\
AdaptCLIP & -0.500 & -0.333 & -0.418 & -0.317 & -0.383 & -0.650 & -0.683 \\
TrendAD & \textbf{0.850} & \textbf{0.850} & \textbf{0.783} & \textbf{0.767} & \textbf{0.467} & \textbf{0.283} & 0.633 \\
\midrule
\multicolumn{8}{c}{\textit{Local: OVSS mIoU versus pixel AUROC}} \\
\midrule
CLIP & 0.483 & 0.667 & 0.367 & 0.183 & 0.150 & -0.283 & 0.350 \\
WinCLIP & -0.217 & -0.167 & -0.150 & -0.533 & -0.150 & 0.083 & -0.133 \\
AnomalyCLIP & \underline{0.783} & \underline{0.767} & -0.083 & \underline{0.617} & \underline{0.683} & \underline{0.703} & \textbf{0.567} \\
AA-CLIP & -0.183 & -0.483 & \underline{0.450} & 0.083 & -0.400 & -0.033 & -0.267 \\
FAPrompt & 0.333 & 0.017 & 0.117 & 0.217 & 0.317 & 0.600 & 0.383 \\
MRAD-CLIP & 0.567 & 0.517 & -0.017 & \textbf{0.667} & 0.517 & \textbf{0.733} & 0.500 \\
AdaptCLIP & 0.667 & 0.167 & \textbf{0.695} & 0.383 & 0.467 & 0.460 & \underline{0.550} \\
TrendAD & \textbf{0.933} & \textbf{0.867} & 0.233 & 0.467 & \textbf{1.000} & 0.617 & 0.517 \\
\bottomrule\end{tabular*}
\endgroup

\end{minipage}
\par\vspace{4pt}
\begin{minipage}{\textwidth}
\captionsetup{type=table}
\begingroup\centering\small
\captionsetup{type=table,position=top,skip=4pt}
\setlength{\tabcolsep}{2pt}\renewcommand{\arraystretch}{0.95}
\caption{TrendAD AUROC distributions ($n=9$). Range is max$-$min; regret is best minus selected AUROC under the joint rule in Sec.~D.3. AUROC is in \%; gaps are in percentage points.}\label{tab:supp-target-auroc-distribution}
\begin{tabular*}{\textwidth}{@{\extracolsep{\fill}}lrrrrrrrrrrrr@{}}\toprule
& \multicolumn{6}{c}{\textit{Image-level AUROC}} & \multicolumn{6}{c}{\textit{Pixel-level AUROC}} \\
\cmidrule(lr){2-7}\cmidrule(lr){8-13}
\textbf{Target} & \textbf{Trend} ($\boldsymbol{\rho}$) & \textbf{Mean} & \textbf{Min.} & \textbf{Max.} & \textbf{Range} & \textbf{Regret} $\downarrow$ & \textbf{Trend} ($\boldsymbol{\rho}$) & \textbf{Mean} & \textbf{Min.} & \textbf{Max.} & \textbf{Range} & \textbf{Regret} $\downarrow$ \\
\midrule
MVTec-AD & 0.850 & 83.63 & 78.52 & 87.17 & 8.65 & 0.00 & 0.867 & 87.66 & 85.44 & 89.69 & 4.26 & 0.96 \\
VisA & 0.783 & 73.40 & 68.17 & 78.26 & 10.09 & 1.69 & 0.233 & 93.37 & 91.67 & 94.34 & 2.67 & 0.10 \\
BTAD & 0.767 & 87.33 & 81.22 & 92.41 & 11.19 & 1.00 & 0.467 & 88.35 & 77.18 & 93.79 & 16.62 & 2.09 \\
DTD-Syn. & 0.467 & 84.05 & 78.42 & 89.44 & 11.02 & 0.90 & 1.000 & 87.96 & 82.24 & 92.12 & 9.88 & 0.00 \\
DAGM & 0.283 & 92.11 & 86.12 & 96.16 & 10.03 & 0.90 & 0.617 & 82.01 & 73.55 & 87.67 & 14.12 & 5.12 \\
Real-IAD & 0.633 & 65.99 & 63.01 & 68.04 & 5.04 & 1.23 & 0.517 & 91.45 & 87.20 & 93.63 & 6.44 & 0.00 \\
\bottomrule\end{tabular*}\endgroup

\end{minipage}
\end{minipage}
\end{table*}

\begin{table*}[p]
\begin{minipage}[t][\textheight][t]{\textwidth}
\begin{minipage}{\textwidth}
\captionsetup{type=table}
\begingroup\centering\small
\captionsetup{type=table,position=top,skip=4pt}
\setlength{\tabcolsep}{1.5pt}\renewcommand{\arraystretch}{0.90}
\caption{TrendAD AUROC (\%) in descending proxy order. $\dagger$ marks selection by the joint rule in Sec.~D.3. Bold/underline mark best/second-best AUROC per target and task using unrounded values.}\label{tab:supp-target-backbone-auroc}
\begin{tabular*}{\textwidth}{@{\extracolsep{\fill}}l*{7}{c}@{}}\toprule
\textbf{Backbone} & \textbf{Proxy rank} & \textbf{MVTec-AD} & \textbf{VisA} & \textbf{BTAD} & \textbf{DTD-Syn.} & \textbf{DAGM} & \textbf{Real-IAD} \\
\midrule
\multicolumn{8}{c}{\textit{Global: retrieval R@5 versus image AUROC}} \\
\midrule
L/14--L2B & 1 & \underline{86.58} & 75.21 & \textbf{92.41} & \textbf{89.44} & \underline{95.93} & 67.21 \\
L/14--L400M & 2 & 85.61 & \textbf{78.26} & 89.47 & 79.42 & 89.78 & 67.34 \\
B/16--L2B$^{\dagger}$ & 3 & \textbf{87.17} & \underline{76.57} & \underline{91.42} & \underline{88.54} & 95.26 & 66.81 \\
B/32--L2B & 4 & 82.51 & 71.98 & 88.23 & 87.69 & 91.81 & \underline{67.61} \\
B/16--L400M & 5 & 85.65 & 74.70 & 89.76 & 79.31 & 89.09 & 66.57 \\
L/14--OAI & 6 & 85.26 & 75.43 & 82.13 & 84.85 & 94.74 & \textbf{68.04} \\
B/16--OAI & 7 & 81.56 & 70.78 & 81.22 & 83.21 & \textbf{96.16} & 63.99 \\
B/32--L400M & 8 & 79.81 & 68.17 & 85.26 & 78.42 & 86.12 & 63.31 \\
B/32--OAI & 9 & 78.52 & 69.53 & 86.04 & 85.61 & 90.11 & 63.01 \\
\midrule
\multicolumn{8}{c}{\textit{Local: OVSS mIoU versus pixel AUROC}} \\
\midrule
B/16--L2B$^{\dagger}$ & 1 & 88.73 & \underline{94.24} & \underline{91.71} & \textbf{92.12} & 82.55 & \textbf{93.63} \\
B/16--OAI & 2 & \textbf{89.69} & 93.83 & 91.57 & \underline{90.78} & \textbf{87.67} & 92.88 \\
B/16--L400M & 3 & \underline{89.23} & 93.55 & \textbf{93.79} & 90.78 & 81.22 & 92.54 \\
L/14--OAI & 4 & 88.33 & 92.63 & 84.34 & 90.38 & 86.39 & 92.47 \\
B/32--L2B & 5 & 86.58 & 93.68 & 87.87 & 89.72 & 83.61 & 91.29 \\
B/32--OAI & 6 & 87.90 & 92.26 & 77.18 & 87.72 & \underline{86.55} & 87.24 \\
L/14--L400M & 7 & 86.04 & 94.14 & 89.25 & 85.52 & 78.36 & \underline{93.09} \\
L/14--L2B & 8 & 86.95 & \textbf{94.34} & 90.65 & 82.34 & 73.55 & 92.69 \\
B/32--L400M & 9 & 85.44 & 91.67 & 88.78 & 82.24 & 78.14 & 87.20 \\
\bottomrule\end{tabular*}\endgroup

\end{minipage}
\par\vspace{4pt}
\begin{minipage}{\textwidth}
\captionsetup{type=table}
\begingroup\centering\footnotesize\color{black}
\captionsetup{font={small,color=black},position=top,skip=4pt}
\setlength{\tabcolsep}{1pt}\renewcommand{\arraystretch}{1.16}
\caption{Generalization--AD trends across proxy benchmarks and tasks ($n=9$ backbones). Global and local panels correlate proxy scores with six-target mean image and pixel AUROC, respectively. Each Mean column first averages the corresponding dataset scores per backbone, then computes Spearman\textquotesingle s $\rho$. Classification and referring segmentation average five and four datasets, respectively. Citysc. and Context59 denote Cityscapes and Pascal Context59. Bold/underline mark the highest/second-highest correlations in each column at displayed precision.}
\label{tab:supp-proxy-sensitivity}
\label{tab:supp-alternative-proxy-tasks}
\begin{tabular*}{\textwidth}{@{\extracolsep{\fill}}lrrrrrrrrr@{}}\toprule
\multicolumn{10}{c}{\textbf{(a) Global: proxy versus image AUROC}} \\
\midrule
\multirow{2}{*}{\textbf{Method}} & \multicolumn{3}{c}{\textbf{Retrieval}} & \multicolumn{6}{c}{\textbf{Classification}} \\
\cmidrule(lr){2-4}\cmidrule(lr){5-10}
& \shortstack{\textbf{Flickr30K}\\\cite{young2014flickr30k}} & \shortstack{\textbf{COCO}\\\cite{lin2014coco}} & \textbf{Mean} & \shortstack{\textbf{ImageNet}\\\cite{deng2009imagenet}} & \shortstack{\textbf{Caltech-101}\\\cite{feifei2004caltech101}} & \shortstack{\textbf{SUN397}\\\cite{xiao2010sun}} & \shortstack{\textbf{Oxford Pets}\\\cite{parkhi2012pets}} & \shortstack{\textbf{Oxford Flowers}\\\cite{nilsback2008flowers}} & \textbf{Mean} \\
\midrule
CLIP & \underline{0.803} & \underline{0.800} & \underline{0.783} & \underline{0.450} & \underline{0.783} & \underline{0.750} & \underline{0.500} & \underline{0.450} & \underline{0.617} \\
WinCLIP & \underline{0.803} & \underline{0.800} & \underline{0.783} & \underline{0.450} & \underline{0.783} & \underline{0.750} & \underline{0.500} & \underline{0.450} & \underline{0.617} \\
AnomalyCLIP & -0.218 & -0.283 & -0.300 & 0.000 & -0.250 & -0.250 & 0.083 & 0.033 & -0.067 \\
AA-CLIP & -0.201 & -0.467 & -0.417 & 0.183 & -0.183 & -0.400 & 0.000 & 0.117 & 0.017 \\
FAPrompt & 0.192 & 0.083 & 0.033 & 0.100 & 0.133 & 0.067 & 0.217 & 0.133 & 0.167 \\
MRAD-CLIP & -0.017 & -0.250 & -0.150 & 0.000 & -0.300 & -0.300 & -0.250 & -0.150 & -0.233 \\
AdaptCLIP & -0.310 & -0.483 & -0.500 & -0.117 & -0.400 & -0.467 & -0.067 & -0.117 & -0.183 \\
\midrule
TrendAD & \textbf{0.870} & \textbf{0.817} & \textbf{0.850} & \textbf{0.883} & \textbf{0.933} & \textbf{0.867} & \textbf{0.867} & \textbf{0.900} & \textbf{0.950} \\
\bottomrule\end{tabular*}
\par\vspace{7pt}
\begin{tabular*}{\textwidth}{@{\extracolsep{\fill}}lrrrrrrrrrr@{}}\toprule
\multicolumn{11}{c}{\textbf{(b) Local: proxy versus pixel AUROC}} \\
\midrule
\multirow{2}{*}{\textbf{Method}} & \multicolumn{5}{c}{\textbf{OVSS}} & \multicolumn{5}{c}{\textbf{Referring segmentation}} \\
\cmidrule(lr){2-6}\cmidrule(lr){7-11}
& \shortstack{\textbf{VOC20}\\\cite{everingham2010pascal}} & \shortstack{\textbf{Citysc.}\\\cite{cordts2016cityscapes}} & \shortstack{\textbf{ADE20K}\\\cite{zhou2017ade20k}} & \shortstack{\textbf{Context59}\\\cite{mottaghi2014pascalcontext}} & \textbf{Mean} & \shortstack{\textbf{RefCOCO}\\\cite{kazemzadeh2014referitgame,yu2016refcoco}} & \shortstack{\textbf{RefCOCO+}\\\cite{kazemzadeh2014referitgame,yu2016refcoco}} & \shortstack{\textbf{RefCOCOg}\\\cite{mao2016refcocog,nagaraja2016refcocogsplit}} & \shortstack{\textbf{PhraseCut}\\\cite{wu2020phrasecut}} & \textbf{Mean} \\
\midrule
CLIP & 0.217 & 0.317 & 0.267 & \underline{0.700} & 0.483 & \underline{0.700} & \underline{0.700} & 0.617 & 0.617 & 0.650 \\
WinCLIP & -0.467 & -0.317 & -0.200 & -0.100 & -0.217 & -0.233 & -0.233 & -0.050 & -0.033 & -0.183 \\
AnomalyCLIP & 0.683 & 0.633 & \underline{0.600} & 0.633 & \underline{0.783} & 0.650 & 0.650 & \underline{0.683} & \textbf{0.800} & \underline{0.700} \\
AA-CLIP & 0.017 & -0.167 & -0.283 & -0.150 & -0.183 & 0.100 & 0.100 & -0.033 & -0.183 & 0.033 \\
FAPrompt & 0.383 & 0.267 & 0.200 & 0.083 & 0.333 & 0.133 & 0.133 & 0.167 & 0.250 & 0.183 \\
MRAD-CLIP & 0.567 & \underline{0.717} & 0.500 & 0.467 & 0.567 & 0.683 & 0.683 & 0.483 & 0.550 & 0.617 \\
AdaptCLIP & \underline{0.800} & 0.467 & 0.333 & 0.517 & 0.667 & 0.683 & 0.683 & \textbf{0.717} & 0.750 & \underline{0.700} \\
\midrule
TrendAD & \textbf{0.850} & \textbf{0.833} & \textbf{0.867} & \textbf{0.817} & \textbf{0.933} & \textbf{0.750} & \textbf{0.750} & 0.667 & \underline{0.783} & \textbf{0.783} \\
\bottomrule\end{tabular*}
\label{tab:supp-retrieval-proxy-sensitivity}
\label{tab:supp-ovss-individual-proxy-sensitivity}
\label{tab:supp-ovss-proxy-sensitivity}
\endgroup

\end{minipage}
\end{minipage}
\end{table*}

\begin{table*}[p]
\begin{minipage}[t][\textheight][t]{\textwidth}
\begin{minipage}{\textwidth}
\captionsetup{type=table}
\begingroup\color{black}
\centering\small
\captionsetup{font={small,color=black},position=top,skip=4pt}
\setlength{\tabcolsep}{3pt}\renewcommand{\arraystretch}{0.96}
\caption{Sensitivity of the local Generalization--AD Trend to the dense inference used for the OVSS proxy ($n=9$ backbones). Each column correlates an OVSS proxy, averaged over VOC20, Cityscapes, ADE20K, and Context59, with the six-target mean pixel AUROC. Vanilla uses final-layer patch tokens; MaskCLIP uses identity attention without the residual connection; SCLIP uses q--q plus k--k attention; ClearCLIP uses final-block q--q attention without the residual connection and FFN; SC-CLIP adds self-calibration and multi-level aggregation. Correlations use average ranks for ties. Bold and underline mark the highest and second-highest correlations at the displayed precision.}
\label{tab:supp-dense-proxy-sensitivity}
\begin{tabular*}{\textwidth}{@{\extracolsep{\fill}}lrrrrr@{}}\toprule
\textbf{Method} & \textbf{Vanilla} & \textbf{MaskCLIP} & \textbf{SCLIP} & \textbf{ClearCLIP} & \textbf{SC-CLIP} \\
\midrule
\multicolumn{6}{c}{\textit{Local: OVSS mIoU under each dense proxy versus pixel AUROC}} \\
\midrule
CLIP & 0.100 & -0.083 & 0.317 & 0.483 & 0.583 \\
WinCLIP & -0.033 & -0.517 & 0.283 & -0.217 & 0.250 \\
AnomalyCLIP & \underline{0.483} & 0.450 & \textbf{0.667} & \underline{0.783} & \textbf{0.750} \\
AA-CLIP & -0.467 & 0.133 & -0.667 & -0.183 & -0.517 \\
FAPrompt & 0.017 & 0.133 & 0.200 & 0.333 & 0.200 \\
MRAD-CLIP & 0.350 & 0.483 & 0.083 & 0.567 & 0.300 \\
AdaptCLIP & 0.233 & \underline{0.550} & 0.383 & 0.667 & 0.500 \\
\midrule
TrendAD & \textbf{0.683} & \textbf{0.767} & \underline{0.650} & \textbf{0.933} & \underline{0.700} \\
\bottomrule\end{tabular*}
\endgroup

\end{minipage}
\par\vspace{8pt}
\noindent\begin{minipage}[t]{\suppcolumnwidth}
\color{black}
\subsection{Generalization-Proxy Sensitivity}
\label{sec:supp-proxy-selection-stability}
\label{sec:supp-alternative-proxy-tasks}
Table~\ref{tab:supp-proxy-sensitivity} examines the sensitivity of the
Generalization--AD Trend to the benchmarks and tasks used to define the
proxies. We compare retrieval with zero-shot image classification for
global generalization, and OVSS with referring segmentation for local
generalization, while keeping the backbones and AD results fixed.

For classification, we report zero-shot top-1 accuracy using global CLIP
features and the CoOp dataset splits~\cite{zhou2022coop}.
Referring segmentation predicts a mask from a textual description.
We use training-free CLIP as RNN (CaR)~\cite{clip_as_rnn}, replacing
the backbone in mask generation and region classification, and report mIoU.

TrendAD achieves the highest mean-proxy correlations across all four
tasks, maintaining its advantage over the baselines when classification
and referring segmentation replace retrieval and OVSS.
This consistency supports TrendAD's ability to preserve the relationship
between backbone generalization and AD performance across the evaluated
proxy tasks. However, this aggregate advantage is not uniform across
individual referring segmentation benchmarks, where some baselines
achieve higher correlations.

\subsection{OVSS Inference Sensitivity}
\label{sec:supp-ovss-inference-sensitivity}
Table~\ref{tab:supp-dense-proxy-sensitivity} evaluates whether the local
Generalization--AD Trend depends on the inference method used to construct
the OVSS proxy. We compare vanilla patch features,
MaskCLIP~\cite{maskclip}, SCLIP~\cite{sclip},
ClearCLIP~\cite{clearclip}, and SC-CLIP~\cite{scclip} while keeping
the backbones, OVSS benchmarks, and AD results fixed.

TrendAD ranks first with vanilla features, MaskCLIP, and ClearCLIP,
and second with SCLIP and SC-CLIP. ClearCLIP yields the strongest
correlation (0.933), while the other variants also yield positive
correlations (0.650--0.767).
\par
\end{minipage}\hfill%
\begin{minipage}[t]{\suppcolumnwidth}
\color{black}
\section{Cross-Backbone Qualitative Results}
Figure~\ref{fig:supp-backbone-qualitative} compares TrendAD's anomaly
maps for the same images across nine CLIP backbones, ordered by pretrained
OVSS performance. In the MVTec-AD leather and DAGM examples, several
backbones with lower OVSS scores respond strongly outside the annotated
defects. With higher-scoring backbones, responses to the defects are often
easier to distinguish from the background. The difference is less pronounced
in the DTD-Synthetic examples, where several backbones already localize
the annotated defects.
\par
\end{minipage}
\end{minipage}
\end{table*}

\FloatBarrier

\begin{figure*}[p]
\begin{minipage}[c][\textheight][c]{\textwidth}
\captionsetup{type=figure,position=bottom,skip=5pt}\centering
\captionsetup{type=figure}

    \centering
    \includegraphics[trim=24bp 5bp 0bp 16bp,clip,width=\textwidth,height=0.92\textheight,keepaspectratio]{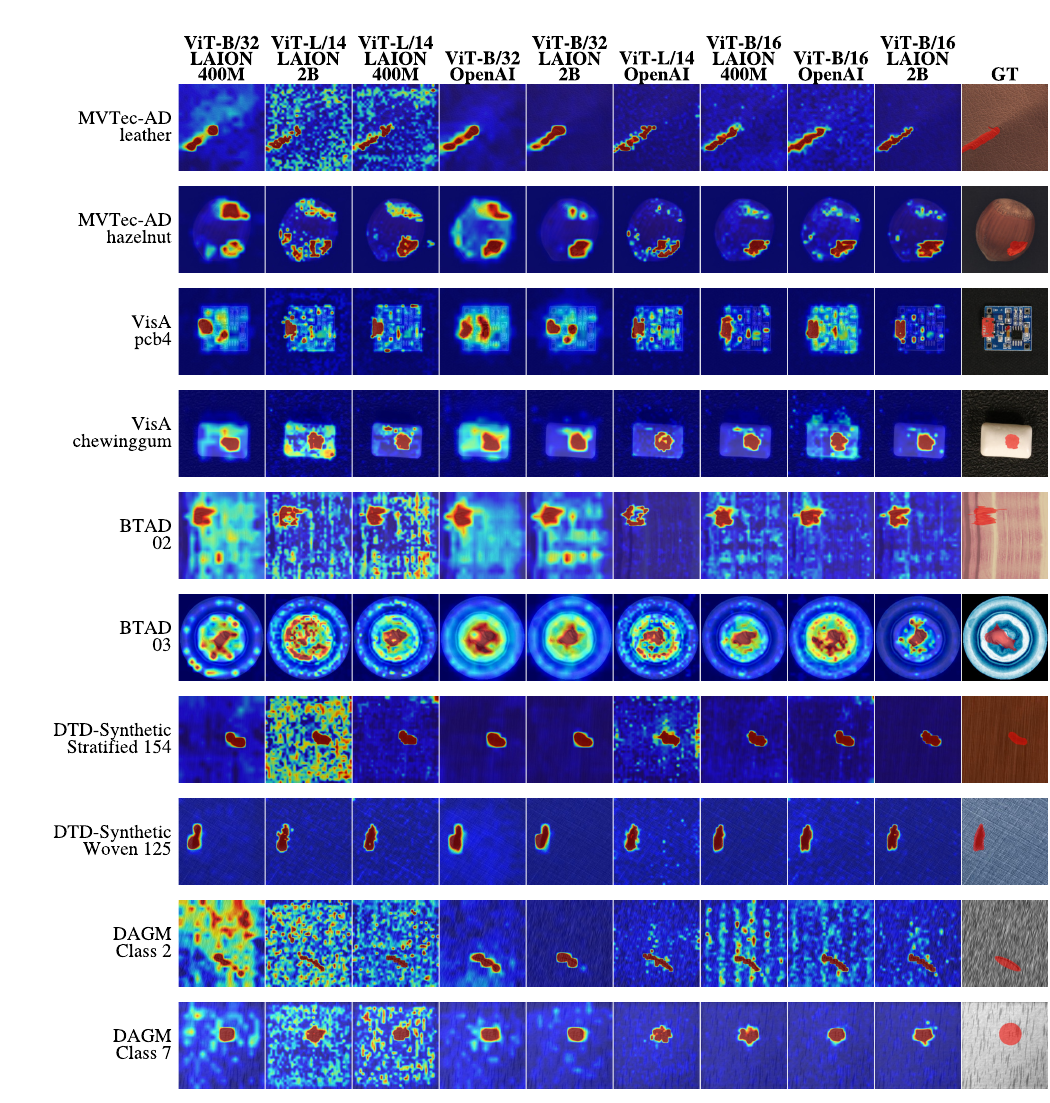}
    \caption{Cross-backbone qualitative localization by TrendAD on representative
    samples from five datasets. The first nine columns show anomaly maps from
    CLIP backbones ordered from lower to higher pretrained OVSS performance,
    while the final column overlays the ground-truth defect in red. The
    selected examples illustrate the overall transition from diffuse or noisy
    responses toward more localized defect evidence as dense generalization
    improves.}
    \label{fig:supp-backbone-qualitative}

\end{minipage}
\end{figure*}

\end{document}